%% file: MolREA.tex
\documentclass[letterpaper]{article} 
\usepackage[preprint]{aaai2027}
\usepackage[hyphens]{url}  
\usepackage{graphicx} 
\usepackage{natbib}  
\usepackage{caption} 
\usepackage{amsmath}
\usepackage{amsfonts}

\title{MolREA: Reaction-Effect Augmented Molecular Representation Learning for Property Prediction}
\author{
    Xiaobo Jin\textsuperscript{\rm 1},
    Bach Hoai Nguyen\textsuperscript{\rm 2},
    Binh P. Nguyen\textsuperscript{\rm 1}\corresponding
}
\affiliations{
    \textsuperscript{\rm 1}School of Mathematics and Statistics, Victoria University of Wellington, Wellington, New Zealand\\
    \textsuperscript{\rm 2}School of Engineering and Computer Science, Victoria University of Wellington, Wellington, New Zealand\\
    xiaobo.jin@vuw.ac.nz, hoai.bach.nguyen@ecs.vuw.ac.nz, binh.p.nguyen@vuw.ac.nz
}

\begin{document}

\maketitle
\pagestyle{plain}
\thispagestyle{plain}

\begin{abstract}
Molecular property predictors typically encode the final structure of a
molecule. MolREA adds reaction context at prediction time. Its reaction
branch is pretrained to predict descriptor differences in recorded
reactant--product pairs. One-step retrosynthesis proposes candidate
precursors. Task adaptation uses product labels and proxy estimates of
precursor properties. The predictor combines precursor features and
reaction signals with the product embedding. On QM9, MolREA reduces mean
RMSE in 58 of 60 encoder--property pairs, with an average relative
reduction of 28.8\% across all pairs. It achieves the best mean performance
among the compared models on four of seven MoleculeNet datasets. On all
five evaluated MoleculeACE datasets, it yields lower mean RMSE on
activity-cliff test molecules than the three reaction-aware baselines.
\end{abstract}

\section{Introduction}

Accurate molecular property prediction is central to efficient drug discovery and molecular design, where experimental screening remains costly and difficult to scale~\cite{ref1,ref2,ref3}. Molecular representation learning addresses this problem by mapping discrete chemical structures into continuous representations for downstream prediction~\cite{ref4}. Existing methods encode molecules from SMILES sequences, 2D graphs, 3D geometries, or multimodal views~\cite{ref5,ref6}. Although these paradigms have improved molecular property prediction, they mostly describe the final product structure and leave reactant-to-product transformation context underexplored.

This limitation is particularly relevant in analogue-based molecular design,
where molecules often share a scaffold but differ through localized chemical
transformations~\cite{ref8,ref13}. Consider two products with the same
molecular core but different linkers: an amide analogue,
$\mathrm{Core}$--$\mathrm{NHCO}$--$\mathrm{R}$, and a sulfonamide analogue,
$\mathrm{Core}$--$\mathrm{NHSO_2}$--$\mathrm{R}$. From the final product
graphs alone, the two molecules remain highly similar because most atoms and
bonds belong to the shared scaffold, so product-centric graph encoders may
place them close in representation space. This situation is related to
activity-cliff-like cases, where structurally similar analogues can exhibit
large property differences~\cite{ref12,ref15}. Reaction-derived context
provides a more explicit decomposition: both products can be associated with
a shared amine-containing precursor, while the introduced building block
changes from an acyl fragment to a sulfonyl fragment. This precursor-product
relation helps identify that the property-relevant change is not a global
scaffold shift, but a local replacement from a carbonyl-containing linker to
a sulfonyl-containing linker, which can alter polarity, hydrogen-bonding
behavior, and electronic characteristics~\cite{ref14,ref14-2}. In this way,
reaction-derived information complements product-only representations by
highlighting local transformations that may otherwise be diluted by global
structural similarity.

Recent studies incorporate reaction information into molecular representation
learning~\cite{ref9,ref11,ref10}, typically as auxiliary supervision through
reactant--product alignment, chemical contrast, or latent-space regularization.
Although effective, reaction information is mainly used during training, while
downstream predictors still rely on product-side embeddings. Consequently,
product-specific context, including precursor fragments, retained scaffolds,
introduced functional groups, and inter-reactant relations, is not explicitly
preserved for prediction. This limits the direct use of transformation-level
cues when local chemical changes are more important than global structural
differences.

To address these gaps, we introduce MolREA, a Reaction-Effect Augmented Molecular Representation framework for molecular property prediction. MolREA follows a three-stage pipeline. First, it learns transferable reactant-to-product transformation patterns from reaction data through multi-task reaction-effect learning. Second, it adapts the learned reaction-effect signals to the target property space. Third, it fuses these signals with product-side structural embeddings for downstream prediction. Through this design, MolREA uses reaction-effect transformation signals as complementary guidance for molecular embeddings, helping prediction models account for transformation-sensitive factors that may be missed by static structural encoders.

Our contributions are summarized as follows:
\begin{itemize}
    \item We propose MolREA, a reaction-effect augmented molecular representation framework that introduces reactant-to-product transformation context into molecular property prediction.

    \item We design a multi-task reaction-effect learning strategy to capture transferable reactant-to-product transformation patterns from reaction data.

    \item We develop a downstream adaptation and fusion mechanism that integrates product-side structural embeddings with reaction-context-conditioned reactant features, predicted property shifts, and reaction-effect hidden states.

    \item We conduct experiments across plug-and-play encoder
enhancement, standard molecular benchmarks, and selected
activity-cliff splits, where MolREA provides complementary
improvements over the evaluated reaction-aware baselines.
\end{itemize}

\begin{figure*}[t]
    \centering
    \includegraphics[width=\linewidth]{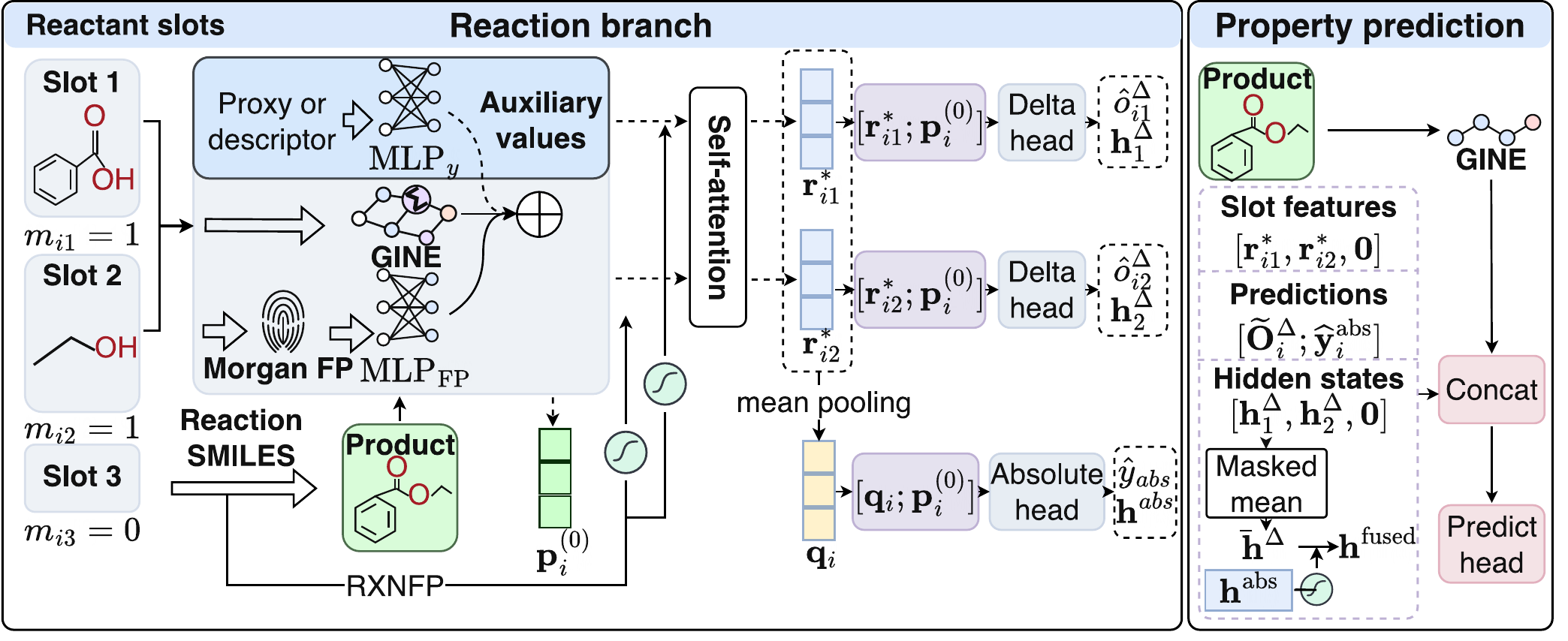}
    \caption{Overview of MolREA. The reaction branch extracts slot-wise reactant representations, delta signals, and absolute product-level signals from the pseudo-reaction context. These reaction-aware features are subsequently integrated with the product-only representation, with masked pooling applied to delta hidden states before adaptive fusion and final property prediction.}
    \label{fig:molrea_overview}
\end{figure*}

\section{Related Work}

\noindent\textbf{Molecular representation and reaction-aware learning.}
Molecular property predictors represent molecules using SMILES
sequences~\cite{ref5,ref16,ref17}, two-dimensional molecular graphs,
three-dimensional geometry, or multiple complementary views. Graph neural
networks use message passing or attention to encode atom--bond connectivity
and serve as common prediction backbones~\cite{ref6,attentivefp}.
Self-supervised methods such as MolCLR learn transferable molecular
representations~\cite{molclr}. Multimodal and mixture-of-experts methods use
complementary views or specialized predictors~\cite{ref21,ref22,ref23}.
These methods primarily represent the target molecule itself. Reaction
context adds information about how the product can form and provides a
precursor reference for modeling property differences. Prior work
incorporates reaction information through reaction fingerprints~\cite{ref29},
contrastive learning, and reaction graphs. MolR contrasts reactants and
products to learn molecular embeddings~\cite{ref9}. RXGL and CSGL learn
molecular embeddings from reaction-level structural
relations~\cite{ref11,ref10}. Retrosynthesis can provide candidate precursors
for a pseudo-reaction context~\cite{ref30,ref31}. MEvoN uses molecular
similarity to build evolutionary paths that provide auxiliary context for
prediction~\cite{ref24}. Reaction-aware methods often use reaction information
during pretraining or summarize it in a reaction-level representation.
Their final predictors make limited direct use of reactant-slot features
and task-specific reactant--product differences. Drawing on auxiliary and
delta learning~\cite{ref25,ref27,ref28}, MolREA uses reactant--product
differences as auxiliary supervision and fuses the learned difference
signals with reactant features and the product representation for final
prediction.

\section{Methodology}

Figure~\ref{fig:molrea_overview} shows the reaction branch and the property
prediction branch of MolREA. We pretrain the reaction branch on recorded
USPTO-MIT reactions with descriptor differences as supervision. Downstream
adaptation uses product labels and estimates for candidate precursors to
learn task-specific differences. The adapted branch then supplies frozen
reaction features to the final property predictor. Appendix~\ref{sec:supp_method_details}
provides the full equations and tensor dimensions.

\subsection{Molecular and Reaction Context Representations}

For a molecule \(x\), let \(G(x)\) be its molecular graph and \(\mathbf f(x)\)
its Morgan fingerprint. The reaction branch uses a GINE encoder~\cite{ref6} to compute
\(\mathbf g_{\mathrm{rxn}}(x)=\phi_{\mathrm{rxn}}(G(x))\in\mathbb R^H\)
for both reactants and products. The property prediction branch uses a
separate encoder \(\phi_{\mathrm{prop}}\) for the target product \(p_i\).
For graph backbones, its embedding is
\(\mathbf g_{\mathrm{prop}}(p_i)=\phi_{\mathrm{prop}}(G(p_i))\).
The backbone can be replaced by another graph or fingerprint encoder.
Each produces an \(H\)-dimensional embedding for the same fusion module.

Pretraining uses reactants from recorded reactions.
\mbox{AiZynthFinder}~\cite{ref30,ref31} generates one-step retrosynthetic proposals
for each downstream product. We retain the first nonempty proposal in the
stored expansion order. Its precursor set and \(p_i\) form a pseudo-reaction
context for adaptation and prediction. The graph branch retains at most
\(K_{\max}=3\) ordered reactant slots, with
\(m_{ik}=1\) for a valid slot and zero for padding. RXNFP~\cite{ref29}
encodes the complete reaction SMILES \(s_i\) as
\(\mathbf u_i=\operatorname{RXNFP}(s_i)\in\mathbb R^{d_u}\).
The downstream SMILES includes the entire candidate precursor set before
graph-slot truncation. The model represents a reaction input as
\begin{equation}
\mathcal R_i=\big(p_i,(r_{ik})_{k=1}^{K_{\max}},\mathbf u_i,\mathbf m_i\big),
\end{equation}
where \(r_{ik}\) is the reactant in slot \(k\) and \(\mathbf m_i\) collects
the slot masks. The reaction gate takes the RXNFP embedding directly.
When the search yields no valid proposal, all reactant slots are masked
and \(\mathbf u_i\) is zero. The product input is retained. If a proposal
is available but its RXNFP embedding is missing, the embedding is set to
zero and the valid reactant slots are retained.

\subsection{Reaction-Effect Modeling}

The reaction branch initializes reactant and product states, conditions the
reactant states on the reaction embedding, and models interactions among
the valid reactants. A fingerprint projection gives
\(\mathbf a^{\mathrm{fp}}(x)=\mathrm{MLP}_{\mathrm{fp}}(\mathbf f(x))\).
For reactant \(r_{ik}\), let \(\widetilde v_{ikt}\) be standardized auxiliary
value \(t\). These values are descriptors in pretraining and proxy
estimates in downstream adaptation. A shared scalar encoder maps each
value to an \(H\)-dimensional vector. Their mean, followed by layer
normalization \(\mathrm{LN}\), gives
\begin{equation}
\mathbf a^y(r_{ik})=\mathrm{LN}\left(
\frac{1}{T}\sum_{t=1}^{T}\mathrm{MLP}_{y}(\widetilde v_{ikt})
\right).
\label{eq:molrea_aux_values}
\end{equation}
The auxiliary embedding has a fixed width as the number \(T\) of values
changes across stages. The mean summarizes the values without retaining
their dimension identities. The delta heads are task-specific.

The reactant state combines the graph embedding, fingerprint, and auxiliary
values. The product state uses its graph and fingerprint. This design
reserves the product descriptors or labels for supervision. The two
initial states are
\begin{equation}
\begin{aligned}
\mathbf r^{(0)}_{ik}
&=\mathrm{LN}\big(\mathbf g_{\mathrm{rxn}}(r_{ik})+
 \mathbf a^{\mathrm{fp}}(r_{ik})+\mathbf a^y(r_{ik})\big),\\
\mathbf p^{(0)}_i
&=\mathrm{LN}\big(\mathbf g_{\mathrm{rxn}}(p_i)+
 \mathbf a^{\mathrm{fp}}(p_i)\big).
\end{aligned}
\end{equation}

The reaction gate maps \(\mathbf u_i\) from \(d_u\) to \(H\) dimensions.
It applies the same reaction-level weights to the features of each valid
reactant in the context.
\begin{equation}
\begin{aligned}
\mathbf z_i&=\sigma(\mathbf W_g\mathbf u_i+\mathbf b_g),\\
\bar{\mathbf r}_{ik}&=
m_{ik}\big(\mathbf r^{(0)}_{ik}\odot\mathbf z_i\big),
\end{aligned}
\end{equation}
where \(\sigma\) is the sigmoid and \(\odot\) is the elementwise product.
Masked multi-head self-attention updates each valid slot using the valid
slots in the same reaction. Residual connections, layer normalization,
and a feed-forward block give the contextualized features
\(\mathbf R_i^*\). Invalid slots are reset to zero after the block. An
empty context produces zero reactant features.

Each delta head receives the contextualized feature of one reactant and
the initial state of its product.
\begin{equation}
\widehat o^\Delta_{ikt}=
\mathrm{Head}^\Delta_t\big([\mathbf R^*_{ik};\mathbf p^{(0)}_i]\big).
\end{equation}
Brackets denote concatenation. The head maps the \(2H\)-dimensional input
through \(H\) and \(H/2\) dimensions to a scalar. Its \(H/2\)-dimensional
penultimate state \(\mathbf h^\Delta_{ikt}\) is retained for fusion.
The scalar describes the difference between this reactant and the product
within their shared reaction context.

\subsection{Descriptor-Supervised Reaction-Effect Pre-training}

Pretraining uses eight molecular descriptors computed with
RDKit 2023.09.6~\cite{rdkit}. For each descriptor, we fit its mean and population
standard deviation on the reactants and products in the training subset
of the pretraining corpus. Let \(\widetilde y_t^{\mathrm{pre}}(x)\) be the resulting
standardized value for molecule \(x\). The reaction branch receives the
standardized reactant values as auxiliary inputs. The target for each
valid slot is
\begin{equation}
\Delta^{\mathrm{pre}}_{ikt}
=\widetilde y_t^{\mathrm{pre}}(p_i)
 -\widetilde y_t^{\mathrm{pre}}(r_{ik}),
\qquad t=1,\ldots,8 .
\end{equation}
Thus, the product descriptor enters the supervision and the corresponding
head learns a precursor--product comparison.

For a minibatch \(\mathcal B\), let \(\Omega_t\) be the supervised pairs
\((i,k)\) for task \(t\), and let \(d_{ikt}\) be the corresponding delta
target. In pretraining, all descriptors use
\(\Omega_t=\{(i,k):i\in\mathcal B,\ m_{ik}=1\}\) and
\(d_{ikt}=\Delta^{\mathrm{pre}}_{ikt}\). The same loss form is used in
downstream adaptation with its own mask, targets, and learned weights.
\begin{equation}
\begin{aligned}
\ell_t&=\frac{\sum_{(i,k)\in\Omega_t}
(\widehat o^\Delta_{ikt}-d_{ikt})^2}{\max(|\Omega_t|,1)},\\
\mathcal L_\Delta&=\sum_{t=1}^{T}
 \big[\exp(-\rho_t)\ell_t+\rho_t\big].
\end{aligned}
\label{eq:molrea_common_delta_loss}
\end{equation}
Only eligible pairs contribute squared error. The term
\(\rho_t\) is a learned log-variance that balances prediction errors across
targets with different scales. The pretrained reaction backbone initializes
the next stage.

\subsection{Downstream Adaptation}

Downstream adaptation fine-tunes the pretrained reaction branch on the
generated contexts. Each training sample provides the product label.
A three-layer MLP proxy estimates the corresponding precursor values.
We normalize its input descriptors and fit its parameters with training
products. The fixed proxy then estimates the generated reactants in each
split. Appendix~\ref{sec:supp_proxy_details} gives the proxy architecture
and descriptor sets.
Let \(s_t^{\mathrm{ft}}(r_{ik})\) be the estimate for precursor \(r_{ik}\)
on task \(t\). It is a continuous value for regression and a probability
in \([0,1]\) for classification. Let \(y_t^{\mathrm{ft}}(p_i)\) be the
product label and let \(\eta_{it}=1\) indicate that it is observed.

We use task-specific statistics \(\mu_t^{\mathrm{ft}}\) and
\(\sigma_t^{\mathrm{ft}}\) from the training split. The statistics are
computed from observed product labels and valid precursor estimates.
The reaction branch uses the standardized proxy value
\((s_t^{\mathrm{ft}}(r_{ik})-\mu_t^{\mathrm{ft}})/\sigma_t^{\mathrm{ft}}\)
as a reactant-side input. The product label is standardized on the same
scale, so the common mean cancels in the difference.
\begin{equation}
\widetilde y^\Delta_{ikt}
=\frac{y_t^{\mathrm{ft}}(p_i)-s_t^{\mathrm{ft}}(r_{ik})}
       {\sigma_t^{\mathrm{ft}}}.
\end{equation}
For regression, the numerator is the difference between the observed
product value and the precursor estimate. For classification, it is the
difference between a binary label and a proxy probability. The delta head
fits the standardized difference as a continuous target in both cases.
Equation~\eqref{eq:molrea_common_delta_loss} gives
\(\mathcal L_\Delta^{\mathrm{ft}}\) with
\(\Omega_t=\{(i,k):i\in\mathcal B,\ m_{ik}=1,\ \eta_{it}=1\}\)
and \(d_{ikt}=\widetilde y^\Delta_{ikt}\).

The absolute head supplies a second training signal at the product level.
It predicts the product label from its initial state and a summary of the
contextualized reactants. Let \(\mathbf X_i\) be a tensor whose \(k\)-th slot
contains \(\mathbf x_{ik}\).
We use the same masked mean for reactant features and delta signals.
\begin{equation}
\operatorname{Pool}_m(\mathbf X_i)
=\frac{\sum_{k=1}^{K_{\max}}m_{ik}\mathbf x_{ik}}
       {\max(\sum_{k=1}^{K_{\max}}m_{ik},1)}.
\end{equation}
It returns zero when all slots are invalid. The absolute head combines
\(\mathbf q_i=\operatorname{Pool}_m(\mathbf R_i^*)\) with the product state.
This head can use the product state even for an empty context. Its prediction is
\begin{equation}
\widehat{\mathbf y}^{\mathrm{abs}}_i
=\mathrm{Head}^{\mathrm{abs}}\big([\mathbf q_i;\mathbf p_i^{(0)}]\big).
\end{equation}
The head also produces a bottleneck state
\(\mathbf h_i^{\mathrm{abs}}\in\mathbb R^{H/2}\).
The absolute loss \(\mathcal L_{\mathrm{abs}}^{\mathrm{ft}}\) is a masked
MSE over \((i,t)\) with \(\eta_{it}=1\). Its regression target is
\((y_t^{\mathrm{ft}}(p_i)-\mu_t^{\mathrm{ft}})/\sigma_t^{\mathrm{ft}}\).
For classification, the absolute target is the binary product label and
the head serves as an auxiliary predictor. The two losses jointly adapt
the reaction branch.
\begin{equation}
\mathcal L_{\mathrm{ft}}
=\mathcal L_\Delta^{\mathrm{ft}}
+\lambda_{\mathrm{abs}}\mathcal L_{\mathrm{abs}}^{\mathrm{ft}},
\qquad \lambda_{\mathrm{abs}}=1 .
\end{equation}

\subsection{Fusion for Property Prediction}

We freeze the adapted reaction branch. The fusion module receives its
contextualized reactant features, delta outputs and hidden states, and
absolute outputs and hidden state. For each task, it pools the valid
slot-level delta features.
\begin{equation}
\begin{aligned}
\bar{\mathbf h}^{\Delta}_{it}&=
\operatorname{Pool}_m((\mathbf h^\Delta_{ikt})_k),\\
\bar o^{\Delta}_{it}&=
\operatorname{Pool}_m((\widehat o^\Delta_{ikt})_k).
\end{aligned}
\end{equation}
A shared gate computes one weight per task using the product embedding,
the pooled delta features, and the absolute features. The absolute
hidden state is shared across tasks and has the same width as the delta
hidden states.
\begin{equation}
\begin{aligned}
\mathbf z_{it}
&=\big[\mathbf g_{\mathrm{prop}}(p_i);
\bar{\mathbf h}^{\Delta}_{it};\mathbf h_i^{\mathrm{abs}};
\bar o^{\Delta}_{it};\widehat y_{it}^{\mathrm{abs}}\big],\\
\alpha_{it}&=\sigma\big(\mathrm{MLP}_{\mathrm{gate}}(\mathbf z_{it})\big),\\
\mathbf h^{\mathrm{fused}}_{it}
&=\alpha_{it}\bar{\mathbf h}^{\Delta}_{it}
 +(1-\alpha_{it})\mathbf h_i^{\mathrm{abs}}.
\end{aligned}
\end{equation}

The averaged delta predictions enter the gate. The final representation
retains the individual slot-level predictions and contextualized reactant
features alongside the absolute predictions and gated hidden states. We
zero invalid slots in
\(\widetilde{\mathbf R}_i^*\) and \(\widetilde{\mathbf O}_i^\Delta\), with
\(\widetilde o^\Delta_{ikt}=m_{ik}\widehat o^\Delta_{ikt}\).
Let \(\mathbf H_i^{\mathrm{fused}}\) collect the fused states across tasks
and let \(\operatorname{vec}\) denote flattening. The final representation is
\begin{equation}
\begin{aligned}
\mathbf e_i^{\mathrm{fus}}=\big[
 &\mathbf g_{\mathrm{prop}}(p_i);
 \operatorname{vec}(\widetilde{\mathbf R}_i^*);
 \operatorname{vec}(\widetilde{\mathbf O}_i^\Delta);\\
 &\widehat{\mathbf y}_i^{\mathrm{abs}};
 \operatorname{vec}(\mathbf H_i^{\mathrm{fused}})\big].
\end{aligned}
\end{equation}
A shared MLP produces all task outputs from \(\mathbf e_i^{\mathrm{fus}}\).
The product encoder and final predictor are trained on observed labels
with the reaction branch fixed. Regression uses MSE on labels standardized
from training product labels. Classification uses binary cross-entropy
with logits. Adaptation and fusion use the same training split. The
validation split selects checkpoints and the test split is held out for
evaluation.

\begin{table}[t]
\centering
{\small
\setlength{\tabcolsep}{4pt}
\begin{tabular}{lcc}
\hline
Backbone & Avg. Rel. RMSE Red. & Improved Targets \\
\hline
GCN & \textbf{35.7\%} & \textbf{10/10} \\
GIN & 29.4\% & 9/10 \\
GraphSAGE & 35.2\% & \textbf{10/10} \\
GAT & 35.3\% & \textbf{10/10} \\
D-MPNN & 23.8\% & 9/10 \\
Morgan-MLP & 13.6\% & \textbf{10/10} \\
\hline
Overall & 28.8\% & 58/60 \\
\hline
\end{tabular}
}
\caption{QM9 plug-and-play results. For each backbone--target pair, we divide
the reduction in mean RMSE by the backbone's mean RMSE. The overall result is
the equally weighted average over all 60 pairs. Per-target RMSE and standard
deviations are reported in Table~\ref{tab:qm9_full}.}
\label{tab:qm9_summary}
\end{table}

\begin{table*}[t]
\centering
{\small
\setlength{\tabcolsep}{3.2pt}
\begin{tabular}{l*{7}{c}}
\hline
Model
& FreeSolv $\downarrow$
& ESOL $\downarrow$
& Lipo. $\downarrow$
& BACE $\uparrow$
& BBBP $\uparrow$
& SIDER $\uparrow$
& Tox21 $\uparrow$ \\
\hline

\textit{Structure}
& & & & & & & \\

AttentiveFP${\star}$
& 4.99 (0.47)
& 1.74 (0.36)
& 1.11 (0.07)
& 81.74 (5.1)
& 87.86 (5.6)
& 58.77 (3.6)
& \textbf{82.23 (2.2)} \\

D-MPNN${\star}$
& \textbf{1.88 (0.47)}
& 0.91 (0.13)
& \textbf{0.64 (0.03)}
& 81.60 (4.5)
& 90.28 (3.8)
& 58.81 (7.0)
& \underline{81.54 (2.6)} \\

HiMol${\star}$
& 2.93 (0.28)
& \underline{0.87 (0.05)}
& 0.70 (0.04)
& 82.44 (4.2)
& 88.86 (4.8)
& 57.78 (4.3)
& 80.81 (1.7) \\

MolCLR${\star}$
& 2.47 (0.53)
& 1.28 (0.08)
& \underline{0.65 (0.05)}
& 82.84 (3.4)
& 87.66 (4.6)
& 58.13 (1.5)
& 78.43 (1.6) \\

\hline
\textit{MoE}
& & & & & & & \\

DA-MoE${\star}$
& 2.78 (0.71)
& 1.13 (0.20)
& 0.69 (0.05)
& 79.60 (7.7)
& 86.83 (5.2)
& 55.61 (3.3)
& 74.00 (2.2) \\

MI-MOE-GIN${\star}$
& 2.33 (0.38)
& 0.94 (0.15)
& 0.70 (0.04)
& \underline{85.15 (1.8)}
& \underline{90.46 (3.5)}
& 60.72 (1.4)
& 80.39 (2.3) \\

\hline
\textit{Reaction}
& & & & & & & \\

MolR
& 2.46 (0.56)
& 1.12 (0.14)
& 0.94 (0.13)
& 73.66 (7.38)
& 87.19 (2.83)
& 56.03 (3.80)
& 72.37 (2.13) \\

RXGL
& 2.76 (0.18)
& 1.18 (0.08)
& 0.93 (0.06)
& 76.28 (6.38)
& 89.91 (5.13)
& 59.72 (2.78)
& 74.60 (2.88) \\

CSGL
& 3.08 (0.76)
& 1.26 (0.16)
& 0.83 (0.04)
& 79.56 (5.73)
& 86.53 (3.30)
& \underline{62.55 (4.84)}
& 74.90 (2.11) \\

\hline
\textit{Ours}
& & & & & & & \\

MolREA
& \underline{1.91 (0.26)}
& \textbf{0.79 (0.15)}
& 0.68 (0.02)
& \textbf{86.81 (4.55)}
& \textbf{91.75 (2.20)}
& \textbf{63.32 (4.18)}
& 80.60 (1.91) \\

\hline
\end{tabular}
}
\caption{Standard benchmark results in RMSE for regression and ROC-AUC (\%) for classification. Best results are
bolded and second-best results are underlined. Results marked with
\(\star\) are taken directly from MI-MoE without re-running. Reaction-aware
baselines and MolREA are evaluated under our reimplementation protocol.
MoE denotes mixture-of-experts methods.}
\label{tab:standard_full}
\end{table*}

\section{Experiments}
\label{sec:experiments}

\subsection{Experimental Setup}

\textbf{Evaluation protocol.}
We evaluate MolREA in four settings: plug-and-play evaluation on QM9,
standard molecular property prediction, activity-cliff prediction, and
ablation analysis. Unless otherwise specified, the reaction encoder is
initialized from reaction-effect pretraining on the processed USPTO-MIT
reaction corpus~\cite{lowe_2012,Schwaller2019}, with preprocessing details
provided in Appendix~\ref{sec:supp_training_protocol}. We report RMSE for regression and
ROC-AUC for classification, and results are averaged over five random seeds
with standard deviations.

We retain at most \(K_{\max}=3\) graph-based reactant slots; contexts with
more than three reactants are truncated during preprocessing. Detailed slot
statistics and implementation settings are provided in Appendix~\ref{sec:supp_context_generation}
and Appendix~\ref{sec:supp_training_protocol}.

\noindent\textbf{Reaction-aware baselines.}
MolR ~\cite{ref9}, RXGL ~\cite{ref11}, and CSGL ~\cite{ref10} were originally designed mainly as pre-training models rather than dataset-specific fine-tuned predictors. For a fair comparison under our evaluation setting, we pre-train all three methods on the same USPTO reaction corpus used by MolREA and fine-tune them on each downstream dataset before evaluation. 

\subsection{Plug-and-Play Evaluation on QM9}

\textbf{Dataset.} We use QM9~\cite{Ramakrishnan2014} as a controlled plug-and-play benchmark to
assess whether MolREA complements different molecular encoders under the same
protocol. We therefore focus on relative gains over each base encoder rather
than treating QM9 as a standalone quantum-property leaderboard. Because QM9
targets have different units and scales, we do not average raw RMSE across
properties. Table~\ref{tab:qm9_full} reports per-property RMSE. Table~\ref{tab:qm9_summary}
summarizes relative RMSE reductions and the number of improved targets.

\noindent\textbf{Baselines.}
We attach MolREA to six molecular encoders: GCN~\cite{gcn}, GIN~\cite{xu2019gin}, GraphSAGE~\cite{graphsage}, GAT~\cite{gat}, D-MPNN~\cite{dmpnn}, and Morgan-MLP~\cite{morganmlp}. This setting evaluates whether MolREA can provide complementary reaction-aware information across different backbone architectures.

\noindent\textbf{Performance comparison.} Table~\ref{tab:qm9_summary} summarizes the plug-and-play results on QM9. MolREA improves 58 out of 60 backbone-property pairs and achieves an average relative RMSE reduction of 28.8\%. The gains are consistent across both message-passing encoders and the fingerprint-based Morgan-MLP baseline, with degradation observed only on two LUMO-related backbone-property pairs. These results suggest that reaction-aware context provides complementary information across different molecular representations, while learned structural encoders can further integrate this context with local molecular neighborhoods.

\begin{table*}[t]
\centering
\begin{minipage}[t]{\columnwidth}
\centering
{\small
\setlength{\tabcolsep}{1.5pt}
\begin{tabular}[t]{@{}l*{5}{c}@{}}
\hline
& ChEMBL & ChEMBL & ChEMBL & ChEMBL & ChEMBL \\
Model & 2147\_Ki & 228\_Ki & 234\_Ki & 239\_EC50 & 244\_Ki \\
\hline
CSGL
& \underline{0.80(0.04)}
& 0.90(0.04)
& \underline{0.83(0.02)}
& \underline{0.94(0.03)}
& 1.00(0.03) \\
MolR
& 1.07(0.03)
& 1.06(0.05)
& 0.89(0.04)
& 1.07(0.01)
& 1.25(0.06) \\
RXGL
& 0.86(0.05)
& \underline{0.89(0.02)}
& \underline{0.83(0.02)}
& \underline{0.94(0.01)}
& \underline{0.98(0.05)} \\
MolREA
& \textbf{0.69(0.01)}
& \textbf{0.74(0.03)}
& \textbf{0.73(0.01)}
& \textbf{0.88(0.02)}
& \textbf{0.88(0.01)} \\
\hline
\end{tabular}
}
\caption{Cliff-only RMSE on the official MoleculeACE CLIF split. Lower is better. Best means are bolded and second-best means are underlined.}
\label{tab:clif_main_only_clif}
\end{minipage}\hfill%
\begin{minipage}[t]{\columnwidth}
\centering
{\small
\setlength{\tabcolsep}{3pt}
\begin{tabular}[t]{lcccc}
\hline
Features
& ESOL $\downarrow$
& FreeSolv $\downarrow$
& BACE $\uparrow$
& BBBP $\uparrow$ \\
\hline
ProdE
& 1.11 (0.11)
& 2.94 (1.33)
& 80.01 (5.72)
& 91.42 (4.15) \\

+ ReactE
& 1.00 (0.28)
& 3.14 (1.08)
& 84.85 (5.32)
& 90.54 (2.20) \\

+ DeltaV
& 0.93 (0.27)
& 2.77 (0.90)
& 85.64 (4.51)
& 90.57 (2.29) \\

+ AbsP
& 0.83 (0.22)
& 2.72 (1.13)
& 85.48 (4.50)
& 91.04 (2.01) \\

+ FusedH
& \textbf{0.79 (0.15)}
& \textbf{1.91 (0.26)}
& \textbf{86.81 (4.55)}
& \textbf{91.75 (2.20)} \\
\hline
\end{tabular}}
\caption{Progressive feature ablation. Results use RMSE for regression
and ROC-AUC (\%) for classification. Best results are bolded.}
\label{tab:ablation_full}
\end{minipage}
\end{table*}

\begin{table*}[t]
\centering
{\small
\setlength{\tabcolsep}{4pt}
\begin{tabular}{l*{5}{c}}
\hline
Model
& ChEMBL2147\_Ki
& ChEMBL228\_Ki
& ChEMBL234\_Ki
& ChEMBL239\_EC50
& ChEMBL244\_Ki \\
\hline
GIN
& 84.65(2.20) $\uparrow$18.9\%
& 92.75(3.52) $\uparrow$20.0\%
& 77.95(0.84) $\uparrow$5.8\%
& 98.95(1.70) $\uparrow$11.4\%
& 100.98(1.80) $\uparrow$13.1\% \\

GIN+Descriptor
& 75.61(1.15) $\uparrow$9.2\%
& 79.44(1.15) $\uparrow$6.5\%
& 75.28(1.87) $\uparrow$2.5\%
& 92.45(1.73) $\uparrow$5.2\%
& \underline{88.67(1.71)} $\uparrow$1.1\% \\

GIN+FP
& 74.55(4.87) $\uparrow$7.9\%
& 79.86(1.99) $\uparrow$7.0\%
& \textbf{66.67(1.38)} $\downarrow$10.1\%
& 92.43(1.33) $\uparrow$5.2\%
& 88.97(2.31) $\uparrow$1.4\% \\

MLP Proxy
& 81.00(1.00) $\uparrow$15.2\%
& 96.00(1.00) $\uparrow$22.7\%
& 85.00(1.00) $\uparrow$13.6\%
& 97.00(2.00) $\uparrow$9.6\%
& 106.00(1.00) $\uparrow$17.3\% \\

GIN+Proxy Output
& 76.47(6.16) $\uparrow$10.2\%
& 85.33(1.60) $\uparrow$13.0\%
& 78.99(2.16) $\uparrow$7.0\%
& 94.04(3.09) $\uparrow$6.8\%
& 91.61(1.54) $\uparrow$4.3\% \\

NoFP-NoRXNFP
& 83.69(1.22) $\uparrow$18.0\%
& 87.64(0.87) $\uparrow$15.3\%
& 77.99(3.10) $\uparrow$5.9\%
& 98.61(3.99) $\uparrow$11.1\%
& 96.91(3.21) $\uparrow$9.5\% \\

Zero-RXNFP
& \underline{68.93(1.27)} $\uparrow$0.4\%
& \underline{76.37(1.20)} $\uparrow$2.8\%
& \underline{72.94(0.62)} $\downarrow$0.7\%
& \underline{88.20(2.00)} $\uparrow$0.6\%
& 88.74(1.43) $\uparrow$1.2\% \\

Random Reactants
& 76.79(1.71) $\uparrow$10.6\%
& 82.36(2.25) $\uparrow$9.9\%
& 77.38(0.39) $\uparrow$5.1\%
& 90.01(1.92) $\uparrow$2.6\%
& 93.03(1.31) $\uparrow$5.7\% \\

Full
& \textbf{68.65(1.06)}
& \textbf{74.24(2.64)}
& 73.43(1.44)
& \textbf{87.66(2.30)}
& \textbf{87.71(0.87)} \\
\hline
\end{tabular}
}
\caption{Ablation results on MoleculeACE activity-cliff molecules. To facilitate comparison among closely spaced results, all RMSE values in
this table are multiplied by \(100\). Best results
are bolded and second-best results are underlined. Arrows indicate the relative
RMSE change of Full versus each variant, with $\uparrow$ denoting improvement
and $\downarrow$ denoting degradation.}
\label{tab:clif_ablation}
\end{table*}

\subsection{Standard Molecular Property Prediction}

\textbf{Datasets.}
We evaluate MolREA on seven standard molecular property benchmarks from
MoleculeNet~\cite{Wu2017MoleculeNetAB}: FreeSolv, ESOL, Lipophilicity, BACE,
BBBP, SIDER, and Tox21. Following MI-MoE~\cite{ref21}, we evaluate curated
records with scaffold splits and report RMSE or ROC-AUC.
Appendix~\ref{sec:supp_training_protocol} provides further details.

\noindent\textbf{Baselines.}
We compare MolREA with structure-centric and pretrained molecular representation methods, including AttentiveFP~\cite{attentivefp}, D-MPNN, HiMol~\cite{himol}, MolCLR~\cite{molclr}, DA-MoE~\cite{damoe}, and MI-MOE-GIN, as well as the reaction-aware baselines MolR, RXGL, and CSGL. 

\noindent\textbf{Performance comparison.}
Table~\ref{tab:standard_full} reports results on standard molecular property benchmarks. MolREA shows competitive average performance across regression and classification tasks. It obtains the lowest RMSE on ESOL and the highest ROC-AUC on BACE, BBBP, and SIDER, while remaining competitive on FreeSolv, Lipophilicity, and Tox21. Since several margins are small or within the reported standard deviations, we avoid broad state-of-the-art claims from this table. Overall, the results indicate that reaction-aware context provides complementary information to standard molecular representations across diverse downstream tasks.

\subsection{Activity-Cliff Prediction on MoleculeACE}
\label{subsec:activity_cliff}

\textbf{Dataset.}
We evaluate activity-cliff prediction on five MoleculeACE-derived datasets: ChEMBL2147\_Ki, ChEMBL228\_Ki, ChEMBL234\_Ki, ChEMBL239\_EC50, and ChEMBL244\_Ki ~\cite{molace}. This experiment follows the official CLIF split provided by MoleculeACE. We report RMSE on activity-cliff test molecules under the official CLIF split, while Table~\ref{tab:clif_main_test} reports results on the full test set.

\noindent\textbf{Baselines.}
We compare MolREA with three reaction-aware baselines, including CSGL, MolR, and RXGL. All methods are evaluated under the same CLIF split protocol. 

\noindent\textbf{Performance comparison.}
Table~\ref{tab:clif_main_only_clif} shows that MolREA is competitive on the activity-cliff benchmarks. These results establish the empirical performance of the complete framework on transformation-sensitive splits, but do not by themselves identify which component is responsible for the improvement. As examined in the mechanism ablation, the additional contribution of the
RXNFP-derived reaction-level embedding is modest and varies across datasets.
This comparison does not isolate the contribution of generated reactants,
because Zero-RXNFP retains the remaining retrosynthesis-derived inputs.

\subsection{Component and Mechanism Ablation}

\textbf{Fusion-feature ablation.}
Table~\ref{tab:ablation_full} evaluates the progressive inclusion of
reaction-side features in the final predictor. Adding reactant representations,
delta values, and absolute predictions generally improves the product-only
baseline, although the effect of each component varies across datasets. The
final addition of the fused task-specific hidden representation yields the best
result on all four benchmarks. These results suggest that MolREA benefits not
only from introducing reaction-aware signals, but also from combining them with
product semantics through adaptive hidden-state fusion. 

\noindent\textbf{Mechanism ablation on activity-cliff splits.}
We further examine whether the activity-cliff results can be
explained by the RXNFP-derived reaction-level embedding or by
simpler auxiliary feature additions. Table~\ref{tab:clif_ablation}
reports cliff-only RMSE, with full-test results in Table~\ref{tab:clif_ablation_test}. Full achieves the best result on four of
the five datasets. On ChEMBL234\_Ki, however, GIN+FP performs
best, while Zero-RXNFP is also slightly better than Full. This
suggests that local substructure patterns captured by Morgan
fingerprints may be particularly informative for this dataset,
whereas the additional reaction-effect components may introduce
unnecessary complexity or noisy auxiliary signals.

The differences between Full and Zero-RXNFP are small on most
datasets, indicating that the independent contribution of the
RXNFP-derived embedding is modest and dataset-dependent.
Zero-RXNFP reuses each fold's adapted reaction checkpoint and sets RXNFP
to zero during fusion training and evaluation. Because Zero-RXNFP retains
the generated reactants and the remaining reaction branch, this comparison does not isolate the
contribution of retrosynthesis-derived reactant context. Although
feature-only variants do not consistently match Full across all
datasets, the strong GIN+FP result on ChEMBL234\_Ki shows that
simple fingerprint features can be preferable for particular
activity-cliff distributions.

In Table~\ref{tab:clif_ablation}, Random Reactants permutes whole precursor sets
separately in the training, validation, and test partitions. The precursor graphs,
Morgan fingerprints, proxy values, and masks follow the replacement set.
Each product retains its cached RXNFP. On the standard benchmarks, both arms
of the pairing comparison in Table~\ref{tab:controlled_downstream} use zero
RXNFP.


\begin{table*}[t]
\centering
\small
\setlength{\tabcolsep}{4pt}
\begin{tabular}{@{}lrrrrrrrr@{}}
\hline
& \multicolumn{3}{c}{Relative RMSE reduction (\%)}
& \multicolumn{4}{c}{ROC-AUC difference (pp)}
& \\
\cline{2-4}\cline{5-8}
Comparison & ESOL & FreeSolv & Lipo & BACE & BBBP & SIDER & Tox21
& Tasks favoring first \\
\hline
Precursors vs. product copies & $-5.87$ & $-1.88$ & $+7.65$ & $+4.85$ & $+1.11$ & $+0.89$ & $+0.57$ & 5/7 \\
Paired vs. shuffled precursors & $+1.64$ & $+4.48$ & $+1.52$ & $+0.65$ & $+0.28$ & $+3.33$ & $-0.60$ & 6/7 \\
BRICS vs. precursors & $+2.17$ & $+1.56$ & $+0.89$ & $-0.80$ & $+0.79$ & $+1.74$ & $+1.45$ & 6/7 \\
Direct delta vs. subtraction & $+3.31$ & $+0.72$ & $+0.66$ & $+0.24$ & $-0.30$ & $+0.45$ & $-0.31$ & 5/7 \\
\hline
\end{tabular}
\caption{Controlled comparisons on the seven standard benchmarks. Changes use
each model's mean across five paired splits. Positive values favor the first
variant in each row. Both variants in each of the first three comparisons use
zero RXNFP. The last comparison uses the original RXNFP in both variants.
Table~\ref{tab:supp_controlled_means} reports full means and standard deviations.}
\label{tab:controlled_downstream}
\end{table*}

\paragraph{Precursor context.}
We compare the generated precursors with three copies of the product,
with shuffled precursor sets, and with up to three fragments obtained
by BRICS~\cite{Degen2008BRICS}.
The architecture and budget are matched, and RXNFP is zero in all
context controls. The shuffle moves the precursor graphs, fingerprints,
proxy values, and masks together within each data partition and
reactant-count group. Table~\ref{tab:controlled_downstream} shows that
generated context helps on Lipo and BACE relative to product copies.
The copies give lower errors on ESOL and FreeSolv. Keeping the original
pairing improves SIDER AUC by 3.33 percentage points over shuffling.
Tox21 favors the shuffle. BRICS performs better on six standard-task
means, and generated precursors give higher AUC on BACE.

\paragraph{Downstream adaptation target.}
With the same inputs, pretrained weights, and budget, we compare
direct delta supervision with fitting the absolute product value in
each slot and subtracting the precursor proxy before fusion. Direct
delta adaptation improves five of the seven task means and reduces ESOL
RMSE by 3.31\%. BBBP and Tox21 favor the subtraction control.

\paragraph{Parameter-matched precursor control on MoleculeACE.}
Both variants share the architecture, pretrained initialization,
budget, and a training-fitted proxy per split. Both use zero RXNFP.
Adaptation normalizes on training product labels alone and averages
slot losses within each product. Copies fill the original valid slots
with the product graph, Morgan fingerprint, and proxy estimate.

Table~\ref{tab:clif_precursor_control} favors precursors on four of five
cliff-only means. They win all five splits on ChEMBL228\_Ki and
ChEMBL239\_EC50. Copies yield lower mean cliff-only RMSE on
ChEMBL234\_Ki. Precursors lower mean full-test RMSE on all five datasets
(Table~\ref{tab:supp_clif_precursor_full_test}).

\begin{table}[t]
\centering
{\small
\setlength{\tabcolsep}{2pt}
\begin{tabular}{@{}lrrrr@{}}
\hline
Dataset & Precursors & Copies & $\Delta$ & Wins \\
\hline
ChEMBL2147\_Ki & 69.95(1.90) & 70.26(4.01) & $+0.32$(4.44) & 2/5 \\
ChEMBL228\_Ki & 73.96(1.36) & 81.71(1.63) & $+7.75$(1.13) & 5/5 \\
ChEMBL234\_Ki & 74.58(1.46) & 73.68(2.06) & $-0.91$(1.24) & 1/5 \\
ChEMBL239\_EC50 & 88.28(1.66) & 91.86(3.88) & $+3.58$(2.54) & 5/5 \\
ChEMBL244\_Ki & 86.78(1.53) & 88.14(2.36) & $+1.37$(3.29) & 3/5 \\
\hline
\end{tabular}
}
\caption{Cliff-only RMSE on MoleculeACE as mean (SD) over five paired
training/validation splits with a fixed official CLIF test set for each
dataset. The paired difference $\Delta$ is copy RMSE minus precursor
RMSE. RMSE and $\Delta$ are scaled by 100. The last column counts splits
with lower precursor RMSE.}
\label{tab:clif_precursor_control}
\end{table}

\paragraph{Pretraining initialization and objective.}
Compared with random initialization, the pretrained backbone reduces
ESOL RMSE from 1.0025 to 0.8062 and increases Tox21 AUC from 0.7921 to
0.8031 in the matched downstream runs. A separate experiment holds the
pretraining inputs, architecture, initialization, and budget fixed
and varies the descriptor objective (Table~\ref{tab:supp_pretraining_controls}).
With one pretraining run per objective, absolute product descriptors give slightly better downstream
means than descriptor differences (ESOL RMSE 0.8032 vs.\ 0.8058 and
Tox21 AUC 0.8058 vs.\ 0.8000). Both groups use direct delta adaptation
across the same five downstream splits per task.

\subsection{Cross-Fitting and Prediction-Only Stacking}

\paragraph{Cross-fitting.}
For ESOL and Tox21, we split the training set into scaffold-disjoint
halves. In each direction, we fit the proxy and adapt the auxiliary model
on one half. We train fusion on that half in-sample and on the other
half for cross-fitting. We average test predictions across directions.
Cross-fitting raises Tox21 AUC from 0.8004 to 0.8137 and ESOL RMSE
from 0.8281 to 0.8818.

\paragraph{Prediction-only stacking.}
We add full features or scalar predictions to the product embedding
using the same product-only checkpoints and cross-fitted splits.
Full features win all five splits per dataset (Table~\ref{tab:supp_cross_fit_stacking}).
Mean ESOL RMSE falls from 1.0331 to 0.7623, and Tox21 AUC rises
from 0.7900 to 0.8153.

\section{Conclusion}

We introduced MolREA, a plug-and-play framework that augments molecular
representations with reaction context. Its reaction branch learns to predict
descriptor differences during pretraining and adapts to each downstream
task. The final predictor combines signals from retrosynthetic precursors
with the product representation. On QM9, MolREA improved the
average performance of all six encoders. It reduced RMSE in 58 of 60
encoder--property pairs, with a mean relative reduction of 28.8\% across
all pairs. On MoleculeNet, MolREA achieved the best mean performance among
the compared methods on four of seven tasks.

On the five evaluated MoleculeACE datasets, MolREA achieved lower mean
RMSE on activity-cliff molecules than all three reaction-aware baselines.
The parameter-matched comparison in Table~\ref{tab:clif_precursor_control}
kept the same slot masks and set RXNFP to zero in both variants. The
original precursors yielded lower mean cliff-only RMSE than product
copies on four of the five datasets. Future work will broaden the
activity-cliff evaluation and study how to combine multiple candidate
routes and account for route quality.

\clearpage
\section*{Acknowledgments}
This study was supported in part by the Endeavour Fund -- Smart Ideas initiative
from the New Zealand Ministry of Business, Innovation and Employment (MBIE)
under contract RTVU2301, the Royal Society of New Zealand through the
Catalyst: Seeding Grant (CSG-VUW2503), and the Explorer Grant 25/910/A from the
Health Research Council of New Zealand. Xiaobo Jin acknowledges support from
the China Scholarship Council (CSC).

\bibliography{MolREA}
\clearpage
\input{appendices}
\end{document}

%% file: appendices.tex
\appendix
\setcounter{secnumdepth}{2}
\setcounter{table}{0}
\setcounter{figure}{0}
\setcounter{equation}{0}
\renewcommand{\thetable}{S\arabic{table}}
\renewcommand{\thefigure}{S\arabic{figure}}
\renewcommand{\theequation}{S\arabic{equation}}

\section{Additional Method Details}

\label{sec:supp_method_details}

\subsection{Reaction Fingerprint Projection}
The reaction gate takes the raw RXNFP vector \(\mathbf u_i\). In the projection
\(\mathbf W_g\mathbf u_i+\mathbf b_g\), the weight matrix
\(\mathbf W_g\) has shape \(H\times d_u\), the bias
\(\mathbf b_g\) has length \(H\), and the sigmoid maps the result to
\(H\) feature weights. Every valid slot in the same context uses these
weights. The slot-level delta compares the precursor's and product's
molecular properties within their shared context. It is a relational
auxiliary prediction at the molecular level.

\subsection{Masked Reactant Attention and Padding Handling}
For each product \(p_i\), the gated reactant representations are stacked as
\[
\bar{\mathbf{R}}_i
=
[\bar{\mathbf{r}}_{i1};
\ldots;
\bar{\mathbf{r}}_{iK_{\max}}]
\in
\mathbb{R}^{K_{\max}\times H},
\]
with the validity mask
\[
\mathbf{m}_i
=
[m_{i1},\ldots,m_{iK_{\max}}],
\qquad
m_{ik}\in\{0,1\}.
\]
A slot is valid when \(m_{ik}=1\); otherwise, it represents zero padding.

Masked multi-head self-attention is applied only among valid reactant slots.
For attention head \(h\), the query, key, and value matrices are
\[
\begin{aligned}
\mathbf Q_i^{(h)} &= \bar{\mathbf R}_i\mathbf W_Q^{(h)},\\
\mathbf K_i^{(h)} &= \bar{\mathbf R}_i\mathbf W_K^{(h)},\\
\mathbf V_i^{(h)} &= \bar{\mathbf R}_i\mathbf W_V^{(h)}.
\end{aligned}
\]
The unnormalized attention scores are
\[
\mathbf{A}_i^{(h)}
=
\frac{
\mathbf{Q}_i^{(h)}
\left(\mathbf{K}_i^{(h)}\right)^{\top}
}{
\sqrt{d_h}
},
\]
where \(d_h\) is the hidden dimension of each attention head.

Before the softmax operation, every invalid key position is assigned a
negative-infinity mask:
\[
\widetilde{A}_{ikl}^{(h)}
=
\begin{cases}
A_{ikl}^{(h)}, & m_{il}=1,\\
-\infty, & m_{il}=0.
\end{cases}
\]
Consequently, padded key slots receive zero attention probability:
\[
P_{ikl}^{(h)}
=
\frac{
\exp\!\left(\widetilde{A}_{ikl}^{(h)}\right)
}{
\sum_{j=1}^{K_{\max}}
\exp\!\left(\widetilde{A}_{ikj}^{(h)}\right)
}.
\]
The output for query slot \(k\) is
\[
\mathbf{o}_{ik}^{(h)}
=
\sum_{l=1}^{K_{\max}}
P_{ikl}^{(h)}
\mathbf{v}_{il}^{(h)}.
\]
After attention, outputs corresponding to invalid query slots are explicitly
masked:
\[
\widetilde{\mathbf{o}}_{ik}^{(h)}
=
m_{ik}\mathbf{o}_{ik}^{(h)}.
\]
Thus, an invalid slot can neither contribute as a key or value nor retain an
attention output as a query.

The outputs from all attention heads are concatenated and passed through the
output projection, residual connection, and feed-forward block. The validity
mask is reapplied after these operations so that padded slots remain exactly
zero in the final contextualized reactant tensor
\[
\mathbf{R}^{*}_i
\in
\mathbb{R}^{K_{\max}\times H}.
\]

When
\[
\sum_{k=1}^{K_{\max}}m_{ik}=0,
\]
no valid key exists and a conventional masked softmax would be undefined.
Therefore, the attention block is bypassed for this boundary case and the
contextualized reactant tensor is defined directly as
\[
\mathbf{R}^{*}_i
=
\mathbf{0}_{K_{\max}\times H}.
\]
This handling guarantees that zero-reactant contexts and padded slots do not
introduce numerical artifacts or spurious reaction-side information.

\subsection{Downstream Normalization and Reaction-Effect Targets}
For each downstream task \(t\), the normalization statistics are computed
exclusively from the official training split. Let
\(y^{\mathrm{ft}}_t(p_i)\) denote the observed label of training product
\(p_i\), and let \(s^{\mathrm{ft}}_t(r_{ik})\) denote the internal proxy
estimate for its \(k\)-th valid generated reactant. For the main benchmark
adaptation runs, the normalization pool is
\begin{equation}
\begin{aligned}
\mathcal{V}^{\mathrm{ft}}_t
={}&
\left\{
y^{\mathrm{ft}}_t(p_i)
\mid
i\in\mathcal{D}_{\mathrm{train}},
\eta_{it}=1
\right\}
\\
&\uplus
\left\{
s^{\mathrm{ft}}_t(r_{ik})
\mid
i\in\mathcal{D}_{\mathrm{train}},
m_{ik}=1
\right\}.
\end{aligned}
\end{equation}
where \(\eta_{it}\in\{0,1\}\) indicates whether the product label is observed
and \(m_{ik}\in\{0,1\}\) indicates whether the reactant slot is valid.
The multiset union \(\uplus\) retains repeated occurrences. The pool
includes only finite values. A proxy value from a valid training slot can
enter the pool even if the corresponding product label is missing.
Delta supervision requires both \(\eta_{it}=1\) and \(m_{ik}=1\).

The task-specific mean and population standard deviation are
\begin{equation}
\begin{aligned}
\mu_t^{\mathrm{ft}}&=\operatorname{Mean}(\mathcal V_t^{\mathrm{ft}}),\\
\sigma_t^{\mathrm{ft}}&=\max\big(\operatorname{Std}(\mathcal V_t^{\mathrm{ft}}),10^{-8}\big).
\end{aligned}
\end{equation}
The lower bound prevents division by zero for tasks with near-constant
training values. The archived implementation uses \(\mu_t^{\mathrm{ft}}=0\)
and \(\sigma_t^{\mathrm{ft}}=1\) if no finite values exist for a task. Validation and test labels are never included in
\(\mathcal{V}^{\mathrm{ft}}_t\).

The reactant-side proxy value is standardized as
\begin{equation}
\widetilde{s}^{\mathrm{ft}}_t(r_{ik})
=
\frac{
s^{\mathrm{ft}}_t(r_{ik})-\mu^{\mathrm{ft}}_t
}{
\sigma^{\mathrm{ft}}_t
},
\end{equation}
and the corresponding reaction-effect target is
\begin{equation}
\begin{aligned}
\widetilde{y}^{\Delta}_{ikt}
&=
\frac{
y^{\mathrm{ft}}_t(p_i)-\mu^{\mathrm{ft}}_t
}{
\sigma^{\mathrm{ft}}_t
}
-
\frac{
s^{\mathrm{ft}}_t(r_{ik})-\mu^{\mathrm{ft}}_t
}{
\sigma^{\mathrm{ft}}_t
}\\
&=
\frac{
y^{\mathrm{ft}}_t(p_i)-s^{\mathrm{ft}}_t(r_{ik})
}{
\sigma^{\mathrm{ft}}_t
}.
\end{aligned}
\end{equation}
Thus, the shared mean cancels in the difference, while the target remains on
the same standardized scale as the reactant-side auxiliary input. For
regression, \(s^{\mathrm{ft}}_t(r_{ik})\) is a continuous property estimate.
For classification, it is a probability in \([0,1]\), and the resulting
difference is treated as a continuous auxiliary reaction-effect target.

\subsection{Absolute Targets and Masked Loss}
For a minibatch \(\mathcal B\), the absolute head uses the labeled pairs
\(\Omega_{\mathrm{abs}}=\{(i,t):i\in\mathcal B,\ \eta_{it}=1\}\).
The target depends on the task type:
\begin{equation}
\widetilde y^{\mathrm{abs}}_{it}=
\begin{cases}
\dfrac{y_t^{\mathrm{ft}}(p_i)-\mu_t^{\mathrm{ft}}}
      {\sigma_t^{\mathrm{ft}}}, & \text{regression},\\[4pt]
y_t^{\mathrm{ft}}(p_i), & \text{classification}.
\end{cases}
\end{equation}
The absolute loss averages the squared error over all observed product
labels in the batch:
\begin{equation}
\mathcal L_{\mathrm{abs}}^{\mathrm{ft}}=
\frac{\sum_{(i,t)\in\Omega_{\mathrm{abs}}}
(\widehat y^{\mathrm{abs}}_{it}-\widetilde y^{\mathrm{abs}}_{it})^2}
{\max(|\Omega_{\mathrm{abs}}|,1)}.
\end{equation}
The absolute loss is zero when a batch contains no eligible labels. For
classification, the model fits the continuous delta using the difference
between a binary label and a precursor probability. Keeping that
difference in probability space avoids a logit transform near 0 and 1.
The final classifier uses binary cross-entropy with logits on observed
product labels. Final fusion uses regression statistics fitted separately
on training product labels.

\subsection{Fusion Tensor Definitions and Dimensions}
Let \(H\) denote the common hidden dimension, \(K_{\max}\) the maximum
number of graph-based reactant slots, and \(T\) the number of downstream
tasks. In this subsection, \(\operatorname{vec}(\cdot)\) denotes row-major
flattening, consistent with the tensor flattening order used in the
implementation.

After downstream adaptation, the frozen reaction branch provides the
contextualized reactant tensor
\begin{equation}
\mathbf{R}_i^{*}
=
\begin{bmatrix}
(\mathbf{r}_{i1}^{*})^{\top}\\
\vdots\\
(\mathbf{r}_{iK_{\max}}^{*})^{\top}
\end{bmatrix}
\in
\mathbb{R}^{K_{\max}\times H},
\end{equation}
where \(\mathbf{r}_{ik}^{*}\in\mathbb{R}^{H}\) denotes the representation
of reactant slot \(k\). Expanding the slot-validity mask along the hidden
dimension gives
\begin{equation}
\mathbf M_i=\mathbf m_i\mathbf 1_H^\top
\in\mathbb R^{K_{\max}\times H},
\end{equation}
where \(\mathbf m_i=[m_{i1},\ldots,m_{iK_{\max}}]^\top\).
The masked reactant tensor is therefore
\begin{equation}
\widetilde{\mathbf{R}}_i^{*}
=
\mathbf{M}_i\odot\mathbf{R}_i^{*}
\in
\mathbb{R}^{K_{\max}\times H},
\end{equation}
with
\begin{equation}
\operatorname{vec}
\left(
\widetilde{\mathbf{R}}_i^{*}
\right)
\in
\mathbb{R}^{K_{\max}H}.
\end{equation}

For reactant slot \(k\) and downstream task \(t\), the delta head produces
a scalar output \(\widehat{o}_{ikt}^{\Delta}\in\mathbb{R}\) and a
penultimate hidden representation
\(\mathbf{h}_{ikt}^{\Delta}\in\mathbb{R}^{H/2}\). The masked scalar output
is
\begin{equation}
\widetilde{o}_{ikt}^{\Delta}
=
m_{ik}\widehat{o}_{ikt}^{\Delta}.
\end{equation}
Consistent with the implementation, these outputs are arranged with tasks
as rows and reactant slots as columns:
\begin{equation}
\widetilde{\mathbf{O}}_i^{\Delta}
=
\left[
\widetilde{o}_{ikt}^{\Delta}
\right]_{\substack{t=1,\ldots,T\\k=1,\ldots,K_{\max}}}
\in
\mathbb{R}^{T\times K_{\max}}.
\end{equation}
Row-major flattening therefore follows a task-major order: all reactant-slot
outputs for task \(t\) are concatenated before those of task \(t+1\). Thus,
\begin{equation}
\operatorname{vec}
\left(
\widetilde{\mathbf{O}}_i^{\Delta}
\right)
\in
\mathbb{R}^{TK_{\max}}.
\end{equation}

For each task, the slot-level delta hidden states and scalar outputs are
aggregated over valid reactants:
\begin{equation}
\bar{\mathbf{h}}_{it}^{\Delta}
=
\operatorname{Pool}_{m}
\left(
[\mathbf{h}_{i1t}^{\Delta};
\ldots;
\mathbf{h}_{iK_{\max}t}^{\Delta}]
\right)
\in
\mathbb{R}^{H/2},
\end{equation}
\begin{equation}
\bar{o}_{it}^{\Delta}
=
\operatorname{Pool}_{m}
\left(
[\widehat{o}_{i1t}^{\Delta},
\ldots,
\widehat{o}_{iK_{\max}t}^{\Delta}]
\right)
\in
\mathbb{R}.
\end{equation}
The absolute branch additionally provides
\begin{equation}
\widehat{y}_{it}^{\mathrm{abs}}\in\mathbb{R},
\qquad
\mathbf{h}_{i}^{\mathrm{abs}}\in\mathbb{R}^{H/2}.
\end{equation}

The task-wise gate receives
\begin{equation}
\mathbf{z}_{it}
=
\left[
\mathbf{g}_{\mathrm{prop}}(p_i);
\bar{\mathbf{h}}_{it}^{\Delta};
\mathbf{h}_{i}^{\mathrm{abs}};
\bar{o}_{it}^{\Delta};
\widehat{y}_{it}^{\mathrm{abs}}
\right]
\in
\mathbb{R}^{2H+2}.
\end{equation}
It produces a scalar fusion weight and the corresponding fused hidden state:
\begin{equation}
\alpha_{it}
=
\sigma
\left(
\mathrm{MLP}_{\mathrm{gate}}
(\mathbf{z}_{it})
\right)
\in(0,1),
\end{equation}
\begin{equation}
\mathbf{h}_{it}^{\mathrm{fused}}
=
\alpha_{it}\bar{\mathbf{h}}_{it}^{\Delta}
+
(1-\alpha_{it})\mathbf{h}_{i}^{\mathrm{abs}}
\in
\mathbb{R}^{H/2}.
\end{equation}

The fused task representations are stacked in task-major order:
\begin{equation}
\mathbf{H}_i^{\mathrm{fused}}
=
\begin{bmatrix}
(\mathbf{h}_{i1}^{\mathrm{fused}})^{\top}\\
\vdots\\
(\mathbf{h}_{iT}^{\mathrm{fused}})^{\top}
\end{bmatrix}
\in
\mathbb{R}^{T\times H/2},
\end{equation}
and the absolute outputs are collected as
\begin{equation}
\widehat{\mathbf{y}}_i^{\mathrm{abs}}
=
[
\widehat{y}_{i1}^{\mathrm{abs}},
\ldots,
\widehat{y}_{iT}^{\mathrm{abs}}
]^{\top}
\in
\mathbb{R}^{T}.
\end{equation}
Accordingly,
\begin{equation}
\operatorname{vec}
\left(
\mathbf{H}_i^{\mathrm{fused}}
\right)
\in
\mathbb{R}^{TH/2}.
\end{equation}

The complete molecule-level fusion representation is
\begin{equation}
\begin{aligned}
\mathbf{e}_i^{\mathrm{fus}}
=
\big[
&\mathbf{g}_{\mathrm{prop}}(p_i);
\operatorname{vec}(\widetilde{\mathbf{R}}_i^{*});
\operatorname{vec}(\widetilde{\mathbf{O}}_i^{\Delta});\\
&\widehat{\mathbf{y}}_i^{\mathrm{abs}};
\operatorname{vec}(\mathbf{H}_i^{\mathrm{fused}})
\big].
\end{aligned}
\end{equation}
The fused vector is in \(\mathbb R^{D_{\mathrm{fus}}}\), with
\begin{equation}
D_{\mathrm{fus}}=H+K_{\max}H+TK_{\max}+T+\frac{TH}{2}.
\end{equation}
Finally, the shared output head produces all downstream predictions:
\begin{equation}
\widehat{\mathbf{o}}_i^{\mathrm{ft}}
=
\mathrm{MLP}_{\mathrm{out}}
\left(
\mathbf{e}_i^{\mathrm{fus}}
\right)
\in
\mathbb{R}^{T}.
\end{equation}

\subsection{Role and Limitation of the Auxiliary Task-Space Encoding}
The auxiliary value vector is used as a compact task-space summary rather than
as an identity-preserving representation of individual descriptor or target
dimensions. During reaction-effect pre-training, eight RDKit descriptors
provide supervision for learning reactant-to-product property changes. We do
not assume a one-to-one correspondence between these descriptors and the
labels of a downstream dataset. Instead, the pre-trained reaction branch is
subsequently adapted to the downstream target space whenever the number or
semantics of the target dimensions differ.

As defined in Eq.~\eqref{eq:molrea_aux_values}, MolREA applies a shared scalar encoder
to each auxiliary value and then averages the resulting embeddings. This
parameterization allows the same reaction branch to accept auxiliary vectors
with different dimensionalities without introducing a separate projection
network for every descriptor or task. It also keeps the architecture and the
number of shared encoder parameters independent of the target dimensionality.

This flexibility comes with an expressiveness limitation. Because the same
scalar encoder is applied to every dimension before mean aggregation, the
encoding is permutation invariant with respect to the auxiliary dimensions.
Consequently, two auxiliary vectors containing the same multiset of values but
assigned to different descriptor or task identities produce the same
representation. The encoder therefore summarizes the distribution of
auxiliary values but cannot explicitly distinguish which value corresponds to
which descriptor or downstream target.

This limitation may be particularly relevant for multi-task datasets, where
different target dimensions can have distinct semantics and scales. Although
task-specific delta heads and final prediction heads retain output identity,
they operate after the shared auxiliary representation has already discarded
dimension identity. The current experiments do not include an identity-aware
encoding baseline, and therefore do not establish whether the
permutation-invariant formulation is preferable to alternatives that preserve
descriptor or task identity.

During downstream adaptation, the reactant-side auxiliary values are further
estimated by proxy models rather than obtained from exact reactant labels. As
shown by the proxy ablations, these estimates contain non-negligible errors and
should be interpreted as noisy auxiliary guidance rather than independently
reliable labels. The effects of proxy uncertainty and auxiliary-identity loss
are not isolated separately in the present evaluation.

Identity-aware alternatives include learned descriptor or task embeddings,
dimension-specific projection layers, and masked fixed-order vector encoders.
Such designs may preserve dimension semantics while retaining support for
variable target dimensionality. A systematic comparison of these alternatives
is left to future work.

\section{Experimental Setup and Reproducibility}

\subsection{Retrosynthetic Context Generation}
\label{sec:supp_context_generation}
We used AiZynthFinder version 4.4.1 to perform one-step retrosynthetic
analysis for each target molecule. The preprocessing utility loads an
externally supplied AiZynthFinder configuration YAML and selects the
\texttt{uspto} expansion and filter policies by default. The exact model,
stock, filter, and checkpoint settings are therefore determined by that
configuration file. This setting focuses MolREA on immediate
precursor--product transformations and provides a practical approximation of
molecule-centric reaction context. We do not assume that the retained
retrosynthetic solution is the experimentally verified synthesis route or the
only chemically meaningful route. Instead, the generated contexts are treated
as pseudo-reaction contexts and used only as auxiliary transformation
evidence.

For each molecule, the rank-1 pseudo-reaction context is the first nonempty
one-step candidate in the stored AiZynthFinder expansion order. This
solution provides a candidate precursor set and reaction-related information,
including reactants, reaction-type labels, and reaction-center changes.
Table~\ref{tab:rank1_reactant_count} summarizes the reactant-count
distribution of the retained rank-1 pseudo-reaction contexts across all the
evaluated datasets. A count of 0 indicates that no valid one-step
retrosynthetic solution is found, while a count of 1 indicates a
single-reactant pseudo-reaction context. As shown in the table, setting
\(K_{\max}=3\) covers almost all retained rank-1 pseudo-reaction contexts
before truncation in our datasets.

All rank-1 pseudo-reaction contexts are generated once during preprocessing
and stored in JSON files before model training. Therefore, the reaction
context associated with each product molecule remains fixed across training
runs. For rare cases where a generated context contains more than
\(K_{\max}=3\) reactants, the training pipeline retains the first three
reactants from the stored reaction record. The source
reaction JSON retains the complete generated precursor list. This truncation
is applied only to the reactant slots used by the graph-based reactant branch,
and no random reactant sampling or on-the-fly context generation is performed
during model training. In contrast, the
RxnFP-based reaction-type embedding is computed from the complete generated
pseudo-reaction context before reactant-slot truncation, so the
reaction-level embedding can still preserve information from the full
precursor set.

Records without a matched valid route are retained with three masked,
zero-valued reactant slots and an all-zero RxnFP vector. The same zero-context
fallback is used when the product SMILES cannot be converted to a valid graph.
If a route is valid but its precomputed RxnFP vector is unavailable or has an
unexpected dimension, only the RxnFP vector is replaced by zeros; the valid
reactant slots are retained. Such records still retain their product label and
product-side input where available.

\begin{table*}[!t]
\centering
\begin{tabular}{lccccc}
\hline
Dataset (Total) & 0 & 1 & 2 & 3 & Other ($>3$) \\
\hline
chembl228\_ki (1704) & 0.00\% (0) & 53.64\% (914) & 46.24\% (788) & 0.12\% (2) & 0.00\% (0) \\
chembl234\_ki (3657) & 0.05\% (2) & 31.06\% (1136) & 68.61\% (2509) & 0.25\% (9) & 0.03\% (1) \\
chembl239\_ec50 (1721) & 0.17\% (3) & 81.29\% (1399) & 18.01\% (310) & 0.41\% (7) & 0.12\% (2) \\
chembl244\_ki (3097) & 0.06\% (2) & 29.64\% (918) & 70.29\% (2177) & 0.00\% (0) & 0.00\% (0) \\
chembl2147\_ki (1456) & 0.00\% (0) & 53.30\% (776) & 45.81\% (667) & 0.89\% (13) & 0.00\% (0) \\
ESOL (1115) & 2.51\% (28) & 43.05\% (480) & 53.63\% (598) & 0.72\% (8) & 0.09\% (1) \\
FreeSolv (635) & 4.72\% (30) & 47.09\% (299) & 48.03\% (305) & 0.16\% (1) & 0.00\% (0) \\
Lipo (4100) & 0.10\% (4) & 32.07\% (1315) & 66.93\% (2744) & 0.85\% (35) & 0.05\% (2) \\
BACE (1454) & 0.07\% (1) & 21.46\% (312) & 78.47\% (1141) & 0.00\% (0) & 0.00\% (0) \\
BBBP (1760) & 0.51\% (9) & 47.78\% (841) & 51.14\% (900) & 0.51\% (9) & 0.06\% (1) \\
Tox21 (7381) & 1.88\% (139) & 42.85\% (3163) & 54.21\% (4001) & 0.99\% (73) & 0.07\% (5) \\
SIDER (1225) & 1.06\% (13) & 51.02\% (625) & 47.10\% (577) & 0.57\% (7) & 0.24\% (3) \\
QM9 (131970) & 0.99\% (1311) & 75.74\% (99959) & 23.19\% (30604) & 0.07\% (90) & 0.00\% (6) \\
USPTO (148762) & 0.00\% (0) & 0.00\% (0) & 48.93\% (72791) & 51.07\% (75971) & 0.00\% (0) \\
\hline
\end{tabular}
\caption{Reactant-count distribution of rank-1 pseudo-reaction contexts.}
\label{tab:rank1_reactant_count}
\end{table*}

\subsection{Training and Evaluation Protocol}
\label{sec:supp_training_protocol}
For the seven standard molecular property benchmarks, we follow MI-MoE's
use of curated records, scaffold splits, and RMSE or ROC-AUC. In
Table~\ref{tab:standard_full}, starred values are quoted from MI-MoE.
MolREA and the reaction-aware baselines use our own training protocol.

For QM9, we adopt a molecular-scaffold-based splitting strategy. We first
extract chirality-aware Bemis--Murcko scaffolds using RDKit and group molecules
that share the same scaffold. For each random seed, the scaffold groups are
randomly shuffled and assigned to the training, validation, and test subsets
with approximate proportions of \(8{:}1{:}1\). Each scaffold group is assigned
entirely to a single subset, ensuring that molecules with the same scaffold do
not appear across different subsets and thereby reducing potential leakage
caused by scaffold overlap. Under a given random seed, all six backbone
encoders and their corresponding MolREA-augmented variants use exactly the
same split assignments. Model selection is performed exclusively according to
validation-set performance, and the test set is used only for final
performance evaluation.

For MoleculeACE-derived datasets, the official train/test labels are
preserved. The official training pool is divided into five deterministic
stratified folds based on whether the regression target is above or below the
training-pool median; run seed \(s\) uses fold \(s\bmod 5\) for validation and
the remaining folds for training.

For multi-task classification, we follow the MI-MoE evaluation protocol:
ROC-AUC is computed independently for each task using valid labels only,
single-class tasks are excluded, and the remaining task-wise scores are
averaged within each run before aggregation across random seeds.

Within each run, all stages follow the fixed train/validation/test split of each dataset. Proxy estimators, descriptor normalization statistics, and regression target normalization statistics are fitted using only the training molecules. The learned proxy estimator is then fixed and used to provide reactant-side task-space estimates for subsequent reaction-effect adaptation and fusion training. Retrosynthesis-derived pseudo-reaction contexts are generated from molecular structures without using property labels, so their construction does not access validation or test labels.

Reaction-effect adaptation and final fusion training are both performed on
the training split. The validation split is used for checkpoint selection and,
in stages that use a scheduler, learning-rate scheduling. The test split is
held out for final reporting only
and is not used for proxy fitting, normalization, parameter updates, or model
selection. Unless otherwise specified, MolREA uses AdamW with an initial
learning rate of \(1\times10^{-4}\), weight decay \(1\times10^{-5}\), and a
ReduceLROnPlateau scheduler with a minimum learning rate of
\(1\times10^{-6}\). The hidden dimension is 256 and the attention module uses
8 heads. No patience-based early stopping is used. Validation performance is
evaluated after each epoch, and the checkpoint is updated only when the
validation metric improves; therefore, ties retain the earlier checkpoint.

For the reaction-effect pretraining corpus, we use the USPTO-MIT/USPTO-479K reaction dataset and first merge its training, validation, and test splits. The original reaction records may follow either the $\mathrm{reactants}>\mathrm{reagents/agents}>\mathrm{products}$ format or the $\mathrm{reactants}\gg\mathrm{products}$ format. To obtain a unified transformation representation, we remove reagents, catalysts, solvents, and other reaction-condition fields, and convert all reactions into the $\mathrm{reactants}\gg\mathrm{product}$ form. We then remove reactions containing more than three reactant molecules or multiple product molecules. All reactants and products are parsed and validated using RDKit, and reactions containing molecules that cannot be successfully parsed or sanitized are discarded. Atom-mapping indices are subsequently removed, and each molecular component is converted into its RDKit canonical unmapped SMILES. To avoid exact overlap between pretraining products and downstream test molecules, all pretraining products and downstream test molecules are additionally converted into RDKit canonical isomeric SMILES, and any reaction whose product exactly matches a molecule in the test split of any downstream dataset is removed. Finally, the standardized reaction SMILES are reconstructed and deduplicated according to the complete canonical reaction representation, yielding 148,762 unique reactions for subsequent reaction-effect pretraining.

The USPTO reaction-effect pretraining stage is performed once using a fixed
9:1 train/validation split without a test set. It uses a batch size of 1024,
dropout probability 0.1, and 100 training epochs, with validation loss used
for checkpoint selection. The descriptor-supervised pretraining objective uses
eight RDKit-computable molecular descriptors: LogP, TPSA, HBD, HBA, MW,
RotatableBonds, FractionCSP3, and AromaticProportion. These descriptors cover
complementary physicochemical factors related to lipophilicity, polarity,
hydrogen bonding, molecular size, flexibility, saturation, and aromaticity.
For descriptor \(t\), the mean \(\mu_t^{\mathrm{pre}}\) and population
standard deviation \(\sigma_t^{\mathrm{pre}}\) are computed from all reactants
and products in the pretraining training subset. The standardized descriptor is
\[
\widetilde y_t^{\mathrm{pre}}(x)
=\frac{y_t^{\mathrm{pre}}(x)-\mu_t^{\mathrm{pre}}}
{\sigma_t^{\mathrm{pre}}}.
\]
The downstream reaction-effect adaptation stage
uses a batch size of 128, disables dropout, and is trained for 50 epochs.
During adaptation, the pretrained reaction backbone
remains trainable from the first epoch and uses a fixed learning rate of
\(1\times10^{-5}\), while the delta heads, absolute prediction head, and
task-uncertainty parameters use a fixed learning rate of
\(1\times10^{-4}\). No initial backbone-freezing stage or learning-rate
scheduler is used during this stage. The absolute branch is supervised with
masked MSE for both regression and classification tasks. Regression targets
are standardized using training-split statistics, whereas classification
targets remain in their original binary \(0/1\) form. More specifically, a
per-task mean and population standard deviation are computed from the pooled
collection of observed product labels and valid proxy-estimated reactant
values in the training split, implemented by concatenating all occurrences without
deduplication; missing and non-finite values are excluded, and the standard
deviation is lower-bounded by \(10^{-8}\). Reactant-side values are
standardized with these statistics, and each delta target is
\((y^{\mathrm{ft}}_t-s^{\mathrm{ft}}_t)/\sigma^{\mathrm{ft}}_t\). The masked
delta MSE is first averaged separately for each task and then combined as
\(\sum_t[\exp(-\rho_t)\ell_t+\rho_t]\), where \(\rho_t\) is a learned
task-specific log-variance. If a task has no eligible pairs in a minibatch,
its squared-error term is zero and only its log-variance term \(\rho_t\)
contributes to the delta loss. The regression absolute target is
\((y^{\mathrm{ft}}_t-\mu^{\mathrm{ft}}_t)/\sigma^{\mathrm{ft}}_t\), while the
classification absolute target remains binary. The absolute-loss coefficient
is fixed to \(1\). The final
fusion-based property prediction stage uses the same batch size and is
trained for 100 epochs. For each run, the checkpoint with the best
validation performance is saved and used for final evaluation on the held-out
test set. These hyperparameters are fixed in the configuration before final
test evaluation. All results are averaged over five repeated runs; standard deviations shown as \(0.00\) are due to rounding from values smaller than the displayed
precision.

\paragraph{Internal reactant-side proxy estimator.}
During fine-tuning, a separate proxy estimator was trained for each dataset
and seed using only the downstream training split. Task-specific RDKit
descriptors were standardized using training-set statistics and fed into a
three-layer MLP with hidden dimensions 128 and 64, using LayerNorm, SiLU, and
dropout of 0.1. The dataset-specific seed controlled the internal validation
split and minibatch ordering. The estimator was optimized using masked
mean-squared error for regression and masked binary cross-entropy for
classification. The best internal-validation checkpoint was used to estimate
reactant-side property values for the reaction-effect model. Its complete
optimization protocol is given in Appendix~\ref{sec:supp_proxy_details}.

\subsection{Curated Benchmark Datasets}
We evaluate the model on seven curated molecular property datasets from
MoleculeNet. The processed molecular records follow the same curation
protocol as the reference benchmark study. Briefly, invalid molecular
structures, inorganic compounds, organometallic compounds, and mixtures
are removed; the remaining structures are standardized, canonicalized,
and deduplicated.

\subsection{Hardware and Software Environment}
The workstation used for the original benchmark experiments had the
following hardware and software specifications.

\textbf{Hardware Specifications:}
\begin{itemize}
    \item \textbf{GPU}: 3 $\times$ NVIDIA RTX 4000 Ada Generation (20 GB VRAM per card)
    \item \textbf{CPU}: 11th Gen Intel(R) Core(TM) i5-11500 @ 2.70GHz (12 vCPUs)
    \item \textbf{System Memory (RAM)}: 16 GB
\end{itemize}

\textbf{Software Environment and Dependencies:}
\begin{itemize}
    \item \textbf{Operating System}: Linux
    \item \textbf{CUDA / Driver Version}: CUDA 13.3 (NVIDIA Driver Version: 610.43.02)
    \item \textbf{Python}: 3.10.20
    \item \textbf{Deep Learning Framework}: PyTorch 2.5.1+cu124
    \item \textbf{Graph Neural Network Library}: PyTorch Geometric (PyG) 2.7.0
    \item \textbf{Cheminformatics Toolkit}: RDKit 2023.09.6
    \item \textbf{Machine Learning Framework}: Scikit-Learn 1.7.2
    \item \textbf{Scientific Computing \& Data Processing}: NumPy 1.26.4, Pandas 2.3.3
\end{itemize}

\section{Additional Benchmark and Ablation Results}

\subsection{Complete QM9 Results}
\label{sec:supp_qm9_results}

\paragraph{Selection of QM9 targets.}
The reported QM9 targets were selected to provide representative coverage
of distinct quantum-chemical property categories while avoiding explicitly
redundant quantities. Specifically, the evaluation includes molecular
response properties (\(\mu\) and \(\alpha\)), electronic properties
(LUMO and the HOMO--LUMO gap), molecular extent (\(R^2\)), vibrational
energy (ZPVE), and four thermochemical targets. \(U_0\) is the molecular
internal energy at 0~K. At 298.15~K, \(U_{298}\), \(H_{298}\), and
\(G_{298}\) denote molecular internal energy, enthalpy, and Gibbs free
energy, respectively. All four targets and their RMSEs are reported in
Hartree (Ha). HOMO is not reported separately because it is
algebraically determined by the included LUMO and gap targets,
\(\mathrm{HOMO}=\mathrm{LUMO}-\mathrm{Gap}\), and would therefore add an
explicitly redundant target. \(C_v\) is excluded because it is a
temperature-response quantity, whereas the present evaluation focuses on
static electronic, structural, vibrational, and thermochemical state
properties. This selection is intended to assess whether MolREA provides
consistent complementary information across diverse property types rather
than to constitute an exhaustive QM9 benchmark.

\begin{table*}[!t]
\centering
{\small
\setlength{\tabcolsep}{1.5pt}
\begin{tabular}{@{}l*{10}{c}@{}}
\hline
Model
& \begin{tabular}[c]{@{}c@{}}$\mu$\\(D)\end{tabular}
& \begin{tabular}[c]{@{}c@{}}$\alpha$\\($a_0^3$)\end{tabular}
& \begin{tabular}[c]{@{}c@{}}LUMO\\(mHa)\end{tabular}
& \begin{tabular}[c]{@{}c@{}}Gap\\(mHa)\end{tabular}
& \begin{tabular}[c]{@{}c@{}}$R^2$\\($a_0^2$)\end{tabular}
& \begin{tabular}[c]{@{}c@{}}ZPVE\\(mHa)\end{tabular}
& \begin{tabular}[c]{@{}c@{}}$U_0$\\(Ha)\end{tabular}
& \begin{tabular}[c]{@{}c@{}}$U_{298}$\\(Ha)\end{tabular}
& \begin{tabular}[c]{@{}c@{}}$H_{298}$\\(Ha)\end{tabular}
& \begin{tabular}[c]{@{}c@{}}$G_{298}$\\(Ha)\end{tabular}
\\
\hline
GCN & 1.06(0.06) & 3.06(0.19) & 44.59(0.34) & 37.43(2.17) & 229.74(7.22) & 18.13(0.57) & 9.12(0.68) & 31.27(0.08) & 31.24(0.07) & 31.28(0.12) \\
+MolREA & 0.77(0.02) & 1.19(0.04) & 41.25(0.22) & 11.75(0.62) & 182.47(9.93) & 2.50(0.14) & 2.87(0.22) & 29.49(0.23) & 29.51(0.25) & 29.49(0.24) \\
imp. & 27.66\% & 61.15\% & 7.48\% & 68.62\% & 20.57\% & 86.20\% & 68.51\% & 5.70\% & 5.53\% & 5.70\% \\
\hline
GIN & 0.87(0.06) & 3.72(0.57) & 40.86(0.46) & 15.23(1.35) & 196.21(12.60) & 6.66(0.92) & 11.07(2.58) & 35.09(2.18) & 35.18(2.54) & 35.54(2.34) \\
+MolREA & 0.77(0.02) & 1.18(0.04) & 41.26(0.14) & 11.76(0.57) & 182.43(9.55) & 2.46(0.14) & 3.01(0.10) & 29.49(0.26) & 29.48(0.26) & 29.49(0.26) \\
imp. & 12.00\% & 68.36\% & -0.98\% & 22.77\% & 7.02\% & 62.99\% & 72.83\% & 15.95\% & 16.19\% & 17.03\% \\
\hline
GraphSAGE & 1.05(0.06) & 2.90(0.10) & 44.26(0.33) & 36.39(1.65) & 228.89(5.95) & 18.30(0.68) & 9.02(0.74) & 31.31(0.15) & 31.27(0.21) & 31.31(0.19) \\
+MolREA & 0.77(0.02) & 1.19(0.04) & 41.19(0.26) & 11.73(0.59) & 182.71(9.42) & 2.50(0.12) & 2.96(0.25) & 29.52(0.21) & 29.49(0.21) & 29.49(0.22) \\
imp. & 27.00\% & 59.04\% & 6.94\% & 67.78\% & 20.18\% & 86.36\% & 67.20\% & 5.71\% & 5.68\% & 5.81\% \\
\hline
GAT & 1.04(0.06) & 2.97(0.15) & 44.39(0.36) & 36.21(1.65) & 228.35(6.22) & 18.32(0.84) & 9.81(0.63) & 31.41(0.14) & 31.35(0.18) & 31.36(0.20) \\
+MolREA & 0.77(0.02) & 1.19(0.04) & 41.25(0.15) & 11.74(0.60) & 183.00(9.54) & 2.48(0.12) & 3.14(0.40) & 29.49(0.24) & 29.48(0.24) & 29.50(0.25) \\
imp. & 26.28\% & 59.98\% & 7.07\% & 67.59\% & 19.86\% & 86.44\% & 68.02\% & 6.12\% & 5.97\% & 5.92\% \\
\hline
D-MPNN & 0.85(0.05) & 2.77(0.75) & 37.64(1.08) & 13.52(0.74) & 175.41(12.04) & 7.80(2.31) & 12.47(6.04) & 31.20(2.24) & 30.75(1.42) & 30.60(1.27) \\
+MolREA & 0.76(0.02) & 1.08(0.04) & 41.20(0.18) & 11.24(0.49) & 174.37(8.84) & 2.46(0.12) & 3.01(0.42) & 29.41(0.23) & 29.41(0.22) & 29.40(0.24) \\
imp. & 10.87\% & 60.99\% & -9.45\% & 16.83\% & 0.59\% & 68.42\% & 75.89\% & 5.73\% & 4.39\% & 3.92\% \\
\hline
Morgan-MLP & 0.87(0.03) & 1.39(0.08) & 42.61(0.27) & 14.09(0.58) & 204.70(7.49) & 3.93(0.10) & 4.77(0.29) & 31.98(0.09) & 31.99(0.11) & 32.00(0.12) \\
+MolREA & 0.77(0.02) & 1.15(0.02) & 41.27(0.27) & 11.77(0.62) & 184.83(10.12) & 2.41(0.10) & 3.93(0.26) & 29.64(0.22) & 29.62(0.24) & 29.62(0.24) \\
imp. & 11.29\% & 17.23\% & 3.15\% & 16.43\% & 9.71\% & 38.67\% & 17.61\% & 7.32\% & 7.38\% & 7.43\% \\
\hline
\end{tabular}
}
\caption{Full plug-and-play results on QM9. RMSE is reported; lower is better. LUMO, gap, and ZPVE RMSEs are in millihartrees (mHa). The ``imp.'' rows denote relative RMSE reduction after adding MolREA to the corresponding backbone.}
\label{tab:qm9_full}
\end{table*}

\paragraph{Full QM9 Results}
Table~\ref{tab:qm9_full} provides the full plug-and-play results on QM9.
Overall, adding MolREA improves 58 out of 60 backbone--property pairs, with
an average relative RMSE reduction of 28.8\%, indicating that the learned
auxiliary representation can complement different molecular encoders. The
improvements are especially pronounced on \(\alpha\), gap, ZPVE, and
\(U_0\), while consistent gains are also observed on \(R^2\),
\(U_{298}\), \(H_{298}\), and \(G_{298}\).

One possible explanation is that the reaction-effect learning objective
captures molecular variation patterns that are transferable to several
quantum-property targets. However, the present experiment evaluates predictive
performance rather than the causal mechanism underlying these improvements;
it therefore does not establish that global molecular transformation patterns
are their direct source. The only degradations occur on LUMO for GIN and
D-MPNN, whereas all other backbone--property pairs improve. This result
supports MolREA as a broadly compatible auxiliary augmentation, although the
source and target dependence of the improvements requires further targeted
analysis.

\subsection{Full-Test Benchmark Results on MoleculeACE}
\label{sec:supp_cliff_results}

\paragraph{Selection of the activity-cliff evaluation.}
We evaluate MolREA on five representative activity-cliff datasets from the
MoleculeACE benchmark: ChEMBL2147\_Ki, ChEMBL228\_Ki, ChEMBL234\_Ki,
ChEMBL239\_EC50, and ChEMBL244\_Ki. These datasets cover multiple biological
targets and include both \(K_i\)- and \(EC_{50}\)-based activity endpoints,
providing a focused test bed for assessing model behavior under
structure-similar but activity-divergent molecular pairs. We use the official
MoleculeACE data definitions and splits for all five datasets. This experiment
is intended as a representative activity-cliff evaluation rather than an
exhaustive benchmark over all MoleculeACE endpoints.

\paragraph{Full-Test Results for MoleculeACE Activity-Cliff Prediction}
\begin{table*}[!t]
\centering
{\small
\setlength{\tabcolsep}{6pt}
\begin{tabular}{l*{5}{c}}
\hline
Model
& ChEMBL2147\_Ki
& ChEMBL228\_Ki
& ChEMBL234\_Ki
& ChEMBL239\_EC50
& ChEMBL244\_Ki \\
\hline
CSGL
& \underline{0.89(0.03)}
& 0.93(0.03)
& \underline{0.85(0.03)}
& 0.85(0.02)
& 0.92(0.01) \\
MolR
& 1.17(0.04)
& 1.09(0.06)
& 0.97(0.05)
& 1.00(0.02)
& 1.25(0.09) \\
RXGL
& 0.95(0.03)
& \underline{0.91(0.02)}
& 0.87(0.02)
& \underline{0.84(0.02)}
& \underline{0.91(0.02)} \\
MolREA
& \textbf{0.70(0.03)}
& \textbf{0.74(0.02)}
& \textbf{0.73(0.01)}
& \textbf{0.76(0.01)}
& \textbf{0.80(0.01)} \\
\hline
\end{tabular}
}
\caption{Activity-cliff prediction results on the full test set under the official MoleculeACE CLIF split. Each column reports Test RMSE. Best results are highlighted in bold, and second-best results are underlined.}
\label{tab:clif_main_test}
\end{table*}

Table~\ref{tab:clif_main_test} reports the full-test results under the
official MoleculeACE CLIF split, complementing the main-paper results on the
activity-cliff subset. MolREA achieves the best full-test RMSE on all five
datasets among the compared reaction-aware baselines. Together with the
cliff-only results, this shows that its performance on activity-cliff
molecules does not generally come at the cost of accuracy on the overall test
distribution. These results are consistent with the usefulness of jointly
modeling product structure and reaction-effect auxiliary signals. However,
they do not independently establish that retrosynthesis-derived reactant
context is the primary cause of the improvement, particularly because the
Zero-RXNFP variant remains close to Full on several datasets.

\subsection{Visualization and Quantitative Separation Analysis of Activity-Cliff Pairs}
\begin{figure}[t]
\centering
\includegraphics[width=\linewidth]{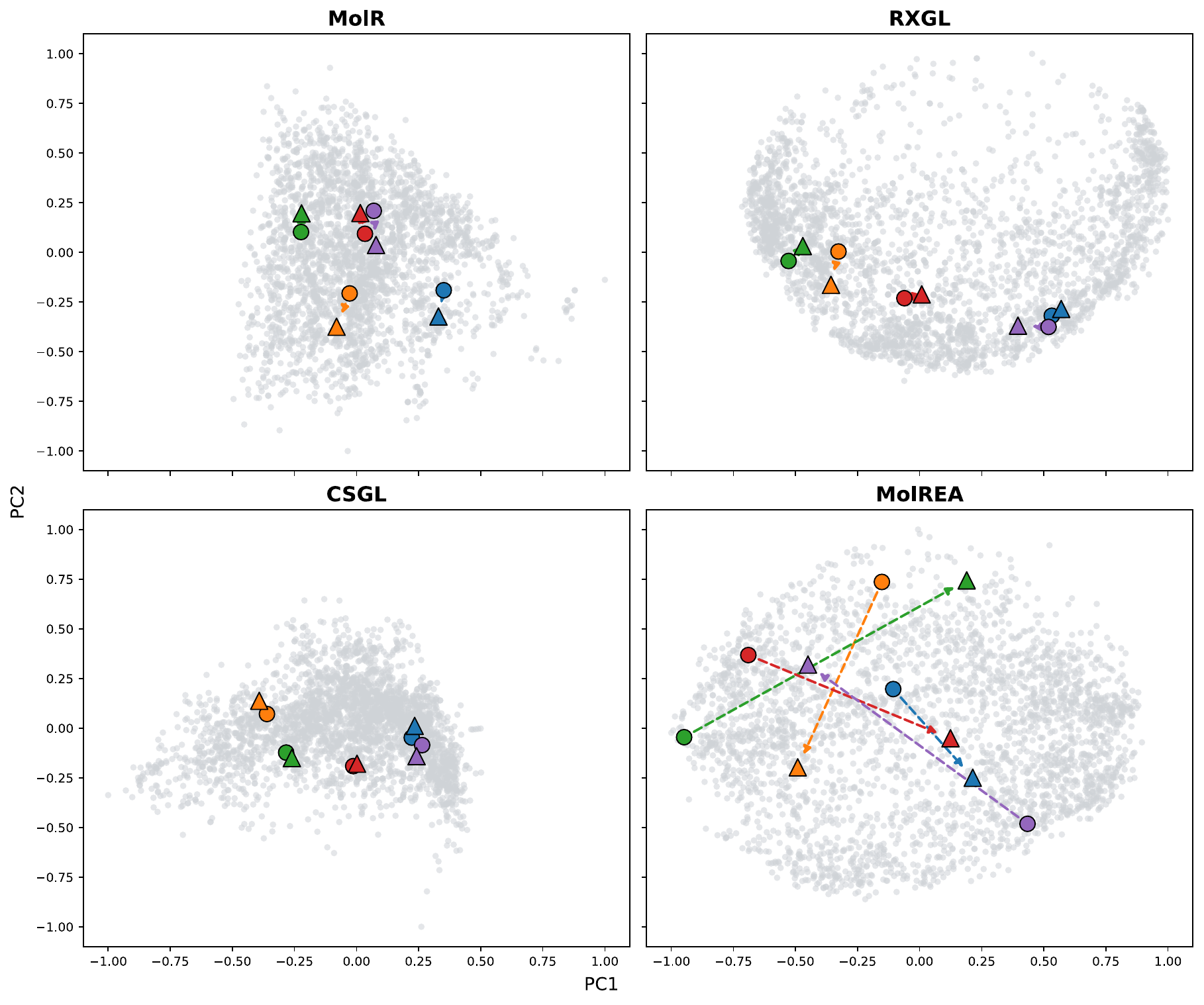}
\caption{PCA visualization of activity-cliff molecule-pair embeddings on ChEMBL244\_Ki. Circles and triangles denote two molecules in a structurally similar pair, and arrows indicate the direction from molecule A to molecule B. The bottom-right panel corresponds to MolREA.}
\label{fig:cliff_pca}
\end{figure}

Figure~\ref{fig:cliff_pca} visualizes five randomly selected activity-cliff
pairs from ChEMBL244\_Ki in the PCA-projected molecular feature space. This
visualization is intended as a qualitative illustration rather than
standalone evidence. Compared with the baseline representations, MolREA shows
clearer separation for most selected pairs, suggesting that the learned
representation is more sensitive to activity-relevant differences among
structurally similar molecules.

To complement the qualitative PCA visualization, we further quantified
activity-cliff pair separation on ChEMBL244\_Ki, the dataset used for the
visualization. For each compared model, molecular embeddings were first
\(L_2\)-normalized and independently projected onto two principal components.
We then computed the Euclidean distance between the two molecules in each
activity-cliff pair in the PCA space. To make the distances comparable across
models with independently fitted PCA spaces, we normalized the mean
activity-cliff pair distance by the mean distance over all unordered molecule
pairs within the same model. The resulting normalized separation score
measures how far activity-cliff pairs are separated relative to the overall
geometry of each model's embedding space; a larger value indicates stronger
relative pair separation.

\begin{table}[t]
\centering
\begin{tabular}{lc}
\hline
Model & Normalized separation score \\
\hline
MolR  & 0.2273 \\
CSGL  & 0.2947 \\
RXGL  & 0.2999 \\
MolREA & \textbf{0.6168} \\
\hline
\end{tabular}
\caption{Normalized activity-cliff pair-separation scores on ChEMBL244\_Ki in
the PCA space. Higher values indicate stronger relative separation of
activity-cliff pairs with respect to the overall embedding geometry.}
\label{tab:cliff_pair_separation}
\end{table}

As shown in Table~\ref{tab:cliff_pair_separation}, MolREA obtains a larger
normalized separation score than the compared reaction-aware baselines. This
suggests that, relative to its overall embedding geometry, MolREA places
activity-cliff molecule pairs farther apart in the PCA-projected
representation space. This quantitative result is consistent with
Figure~\ref{fig:cliff_pca}, where randomly selected ChEMBL244\_Ki
activity-cliff pairs are shown as illustrative examples.

\subsection{Full-Test Results for Mechanism Ablation on Activity-Cliff Splits}

Table~\ref{tab:ablation_definitions} summarizes the exact configuration of
each ablation variant. Unless otherwise stated, all remaining modules are
initialized and trained using the same procedure as the full MolREA model,
with identical data splits, optimization seeds, checkpoint-selection
criteria, and training schedules.

\begin{table*}[!t]
\centering
\small
\begin{tabular}{p{2.7cm}p{4.2cm}p{3.7cm}p{3.1cm}}
\hline
Variant & Modification & Trainable / Frozen Modules & Training Procedure \\
\hline
ProdE
& Uses only the product-side encoder representation
\(\mathbf{g}_{\mathrm{prop}}(p_i)\); all reaction-side inputs are excluded.
& Product encoder and output head are trainable; reaction branch is unused.
& Trained from the same initialization and schedule as the corresponding full model. \\

ReactE
& Adds the masked and flattened contextualized reactant representations
\(\operatorname{vec}(\widetilde{\mathbf R}_i^{*})\) to ProdE.
& Product encoder and final predictor are trainable; the adapted reaction branch is frozen.
& Remaining modules are retrained after adding the reactant representation. \\

DeltaV
& Further adds the masked slot-level delta predictions
\(\widetilde{\mathbf o}_{it}^{\Delta}\).
& Same as ReactE.
& Remaining modules are retrained using the same schedule. \\

AbsP
& Further adds the absolute prediction
\(\widehat y_{it}^{\mathrm{abs}}\).
& Same as DeltaV.
& Remaining modules are retrained using the same schedule. \\

FusedH
& Adds the gated hidden representation
\(\mathbf h_{it}^{\mathrm{fused}}\), yielding the complete MolREA fusion input.
& Product encoder, gate, and output head are trainable; the adapted reaction branch is frozen.
& Trained using the full fusion-stage schedule. \\

Zero-RXNFP
& Sets the RXNFP-derived embedding to zero and retains generated reactant
graphs, fingerprints, and proxy values.
& Fusion modules are trainable. The adapted reaction branch is frozen.
& Reuses each fold's adapted checkpoint and trains fusion with zero RXNFP.
\\

Random Reactants
& Permutes whole precursor sets independently within the training, validation,
and test partitions. The precursor graphs, fingerprints, proxy values, and
masks follow the replacement set. The slot capacity and the product's cached
RXNFP remain fixed.
& The same modules as Full remain trainable or frozen.
& Retrained using the same data split, seeds, and schedule as Full. \\

NoFP-NoRXNFP
& removes the fingerprint inputs for both products and reactants,
and sets the RXNFP-derived reaction embedding to zero, while
retaining the generated reactant graphs, proxy values, and the
remaining reaction-effect architecture.
& Evaluates the reaction branch without fingerprint-based or reaction-level
sequence representations.
& Retrained using the same initialization and optimization protocol as Full.
\\

w/o reaction pre-training
& Initializes the reaction branch randomly instead of loading the reaction-pretrained checkpoint.
& All downstream modules follow the same trainable/frozen configuration as Full.
& Downstream adaptation and fusion training are unchanged. \\

w/o downstream adaptation
& Loads the reaction-pretrained checkpoint but skips the separate
task-specific reaction-effect adaptation stage.
& The pretrained shared reaction encoder is kept fixed, whereas the newly
initialized task-specific delta and absolute prediction heads remain trainable
and are optimized jointly with the fusion module.
& Fusion training uses the same data splits, optimization budget, and
checkpoint-selection protocol as Full. \\
\hline
\end{tabular}
\caption{Definitions of the ablation variants. All variants use identical data
splits, random seeds, optimization budgets, and checkpoint-selection criteria
unless explicitly stated otherwise.}
\label{tab:ablation_definitions}
\end{table*}

\begin{table*}[!t]
\centering
{\small
\setlength{\tabcolsep}{4pt}
\begin{tabular}{l*{5}{c}}
\hline
Model
& ChEMBL2147\_Ki
& ChEMBL228\_Ki
& ChEMBL234\_Ki
& ChEMBL239\_EC50
& ChEMBL244\_Ki \\
\hline
GIN
& \shortstack{0.85(0.02)\\$\uparrow 17.6\%$}
& \shortstack{0.84(0.01)\\$\uparrow 11.8\%$}
& \shortstack{0.80(0.01)\\$\uparrow 8.6\%$}
& \shortstack{0.87(0.02)\\$\uparrow 12.6\%$}
& \shortstack{0.97(0.02)\\$\uparrow 17.2\%$} \\

GIN+Descriptor
& \shortstack{0.74(0.01)\\$\uparrow 5.0\%$}
& \shortstack{\underline{0.75(0.01)}\\$\uparrow 1.4\%$}
& \shortstack{0.76(0.02)\\$\uparrow 4.5\%$}
& \shortstack{0.89(0.01)\\$\uparrow 13.8\%$}
& \shortstack{0.84(0.02)\\$\uparrow 5.2\%$} \\

GIN+FP
& \shortstack{0.81(0.03)\\$\uparrow 13.7\%$}
& \shortstack{0.75(0.02)\\$\uparrow 1.6\%$}
& \shortstack{\textbf{0.71(0.02)}\\$\downarrow 2.8\%$}
& \shortstack{0.77(0.01)\\$\uparrow 0.4\%$}
& \shortstack{0.84(0.01)\\$\uparrow 4.3\%$} \\

MLP Proxy
& \shortstack{0.86(0.01)\\$\uparrow$18.6\%}
& \shortstack{0.93(0.01)\\$\uparrow$20.4\%}
& \shortstack{0.89(0.01)\\$\uparrow$18.0\%}
& \shortstack{0.91(0.01)\\$\uparrow$16.5\%}
& \shortstack{1.04(0.01)\\$\uparrow$23.1\%} \\

GIN+Proxy Output
& \shortstack{0.79(0.01)\\$\uparrow 11.4\%$}
& \shortstack{0.81(0.01)\\$\uparrow 9.3\%$}
& \shortstack{0.82(0.02)\\$\uparrow 10.9\%$}
& \shortstack{0.84(0.01)\\$\uparrow 9.3\%$}
& \shortstack{0.87(0.01)\\$\uparrow 8.6\%$} \\

NoFP-NoRXNFP
& \shortstack{0.83(0.01)\\$\uparrow 15.5\%$}
& \shortstack{0.83(0.03)\\$\uparrow 11.7\%$}
& \shortstack{0.81(0.01)\\$\uparrow 10.5\%$}
& \shortstack{0.86(0.02)\\$\uparrow 11.3\%$}
& \shortstack{0.92(0.02)\\$\uparrow 13.2\%$} \\

Zero-RXNFP
& \shortstack{\underline{0.70(0.03)}\\$\uparrow 0.3\%$}
& \shortstack{0.75(0.02)\\$\uparrow 2.0\%$}
& \shortstack{\underline{0.73(0.01)}\\$\downarrow 0.2\%$}
& \shortstack{\underline{0.76(0.01)}\\$\uparrow 0.2\%$}
& \shortstack{\underline{0.81(0.01)}\\$\uparrow 1.2\%$} \\

Random Reactants
& \shortstack{0.79(0.03)\\$\uparrow 10.7\%$}
& \shortstack{0.81(0.01)\\$\uparrow 9.5\%$}
& \shortstack{0.78(0.02)\\$\uparrow 6.2\%$}
& \shortstack{0.81(0.02)\\$\uparrow 5.9\%$}
& \shortstack{0.89(0.01)\\$\uparrow 9.8\%$} \\

Full
& \textbf{0.70(0.03)}
& \textbf{0.74(0.02)}
& 0.73(0.01)
& \textbf{0.76(0.01)}
& \textbf{0.80(0.01)} \\
\hline
\end{tabular}
}
\caption{
Ablation results on MoleculeACE-derived datasets under the official CLIF
split. Each column reports the overall test RMSE. ``MLP Proxy'' denotes a
standalone descriptor-based predictor applied directly to product molecules,
without the molecular property encoder, reactant context, reaction-effect
encoder, or fusion module. This independent ablation baseline is distinct from
the internal reactant-side proxy estimator used in the Full model. Best results
are highlighted in bold, and second-best results are underlined. Arrows report
the relative RMSE change of the Full model compared with each variant, computed
from the mean values. \(\uparrow\) indicates that Full improves over the
corresponding variant, while \(\downarrow\) indicates that Full performs worse.
}
\label{tab:clif_ablation_test}
\end{table*}

Table~\ref{tab:clif_ablation_test} reports the corresponding overall test RMSE
for the mechanism ablation under the official CLIF split. MolREA achieves the
best full-test RMSE on four of the five datasets and remains competitive on
ChEMBL234\_Ki, where GIN+FP performs best. This pattern indicates that the
cliff-only improvements do not generally come at the cost of performance on
the overall test distribution.

Feature-only variants, including GIN+Descriptor, GIN+FP, and GIN+Proxy Output,
improve over the plain GIN baseline in several cases but do not consistently
dominate across datasets. This suggests that the performance of MolREA cannot
be attributed solely to appending auxiliary molecular features. At the same
time, Zero-RXNFP remains close to Full on most datasets and is slightly better
on ChEMBL234\_Ki. This comparison shows a small, dataset-dependent effect of
the RXNFP embedding on full-test RMSE.
Random Reactants is generally weaker, indicating that arbitrary
reactant assignments can introduce unhelpful signals.
NoFP-NoRXNFP is also substantially weaker; however, this variant
removes both product- and reactant-side fingerprint inputs together
with the RXNFP-derived embedding. Its degradation therefore reflects
a broader loss of molecular and reaction-level information and cannot
be attributed specifically to reactant-side fingerprints.

Overall, these results support the complete MolREA training and fusion
framework over the evaluated feature-stacking alternatives. The relative contribution of the generated precursors remains open in
this group of ablations. Section~\ref{sec:supp_moleculeace_precursor_control}
reports the separate comparison with a parameter-matched product-copy
control. In particular, removing the RXNFP-derived reaction embedding
preserves much of the performance on several datasets, indicating that the
independent contribution of this reaction-level representation is modest and
dataset-dependent. Because the generated reactant graphs, fingerprints, and
proxy values remain available in Zero-RXNFP, this comparison does not determine
the specific contribution of retrosynthesis-derived reactants themselves. The
standalone MLP Proxy is consistently weaker than Full across all five datasets,
with relative RMSE reductions of \(16.5\%\)--\(23.1\%\), indicating that proxy
values alone are insufficient and are most effective when integrated with
product structure and the remaining components of the framework.

\subsection{Ablations of Pretraining and Downstream Adaptation}

\begin{table*}[!t]
\centering
\small
\setlength{\tabcolsep}{5pt}
\begin{tabular}{lccccccc}
\hline
&
\multicolumn{3}{c}{Regression: RMSE $\downarrow$}
&
\multicolumn{4}{c}{Classification: ROC-AUC (\%) $\uparrow$}
\\
\cline{2-4}\cline{5-8}
Variant
& ESOL
& FreeSolv
& Lipophilicity
& BACE
& BBBP
& SIDER
& Tox21
\\
\hline

\begin{tabular}[c]{@{}l@{}}
w/o reaction\\
pre-training
\end{tabular}
& 0.99 (0.13)
& 2.91 (0.83)
& 0.81 (0.05)
& 84.16 (2.47)
& 90.77 (2.23)
& 60.49 (1.21)
& 78.60 (2.14)
\\

\begin{tabular}[c]{@{}l@{}}
w/o downstream\\
adaptation
\end{tabular}
& 0.93 (0.21)
& 2.89 (0.99)
& 0.74 (0.04)
& 84.07 (5.13)
& 89.38 (2.32)
& \textbf{63.46 (3.99)}
& \textbf{80.87 (1.69)}
\\

\hline
MolREA
& \textbf{0.79 (0.15)}
& \textbf{1.91 (0.26)}
& \textbf{0.68 (0.02)}
& \textbf{86.81 (4.55)}
& \textbf{91.75 (2.20)}
& 63.32 (4.18)
& 80.60 (1.91)
\\
\hline
\end{tabular}
\caption{Ablation results on standard molecular property benchmarks.
Regression tasks are evaluated using RMSE, while classification tasks are
evaluated using ROC-AUC in percentage points. Results are reported as mean
(standard deviation) over five random seeds.}
\label{tab:ablation_standard}
\end{table*}

\begin{table*}[!t]
\centering
\small
\setlength{\tabcolsep}{7pt}

\begin{tabular}{lccccc}
\hline
\multicolumn{6}{c}{Complete-Test RMSE $\downarrow$} \\
\hline
Variant
& ChEMBL2147
& ChEMBL228
& ChEMBL234
& ChEMBL239
& ChEMBL244 \\
\hline

\begin{tabular}[c]{@{}l@{}}
w/o reaction\\
pre-training
\end{tabular}
& 0.75 (0.02)
& 0.77 (0.02)
& \textbf{0.73 (0.03)}
& \textbf{0.76 (0.02)}
& 0.84 (0.01) \\

\begin{tabular}[c]{@{}l@{}}
w/o downstream\\
adaptation
\end{tabular}
& 0.81 (0.02)
& 0.82 (0.01)
& 0.79 (0.01)
& 0.87 (0.02)
& 0.94 (0.02) \\

MolREA
& \textbf{0.70 (0.03)}
& \textbf{0.74 (0.02)}
& \textbf{0.73 (0.01)}
& \textbf{0.76 (0.01)}
& \textbf{0.80 (0.01)} \\
\hline
\end{tabular}

\vspace{2mm}

\begin{tabular}{lccccc}
\hline
\multicolumn{6}{c}{Activity-Cliff RMSE $\downarrow$} \\
\hline
Variant
& ChEMBL2147
& ChEMBL228
& ChEMBL234
& ChEMBL239
& ChEMBL244 \\
\hline

\begin{tabular}[c]{@{}l@{}}
w/o reaction\\
pre-training
\end{tabular}
& 0.72 (0.02)
& 0.81 (0.05)
& 0.74 (0.05)
& 0.91 (0.02)
& 0.91 (0.03) \\

\begin{tabular}[c]{@{}l@{}}
w/o downstream\\
adaptation
\end{tabular}
& 0.81 (0.01)
& 0.89 (0.03)
& 0.78 (0.02)
& 1.01 (0.04)
& 0.97 (0.02) \\

MolREA
& \textbf{0.69 (0.01)}
& \textbf{0.74 (0.03)}
& \textbf{0.73 (0.01)}
& \textbf{0.88 (0.02)}
& \textbf{0.88 (0.01)} \\
\hline
\end{tabular}

\caption{Ablation results on the complete test sets and activity-cliff subsets
of MoleculeACE under the official CLIF splits. Results are reported as mean
(standard deviation) over five random seeds. ChEMBL2147, ChEMBL228,
ChEMBL234, and ChEMBL244 use Ki, whereas ChEMBL239 uses EC50.}
\label{tab:ablation_moleculeace}
\end{table*}

\paragraph{Effect of Reaction Pre-training and Downstream Adaptation}
Tables~\ref{tab:ablation_standard} and
\ref{tab:ablation_moleculeace} examine the contributions of reaction
pre-training and downstream reaction adaptation. On the standard regression
benchmarks, the full MolREA model achieves the lowest RMSE on ESOL, FreeSolv,
and Lipophilicity. Removing reaction pre-training consistently degrades
performance, with the largest absolute increase observed on FreeSolv.
Skipping downstream adaptation also weakens all three regression results,
although the degradation is smaller than that caused by removing pretraining
on ESOL and FreeSolv. These results indicate that reaction pre-training
provides a useful transferable initialization, while dataset-specific
adaptation further aligns the pretrained reaction-effect representation with
the downstream regression target.

For classification, the contribution of the two stages is more
task-dependent. The full model performs best on BACE and BBBP, whereas the
variant without downstream adaptation obtains slightly higher mean ROC-AUC on
SIDER and Tox21. However, these differences are small relative to the reported
run-to-run variation. The full model achieves higher mean ROC-AUC than the
variant without reaction pretraining on all four classification datasets.
The mixed effect of downstream adaptation on the
multi-task datasets indicates that task-specific recalibration is not
uniformly beneficial and may depend on label sparsity, task heterogeneity, and
the accuracy of the proxy-derived reactant labels.

The MoleculeACE results show a clearer pattern. On the complete test sets,
the full model achieves the best or tied-best RMSE on all five datasets, while
the variant without downstream adaptation is consistently worse. Removing
reaction pre-training also degrades performance on ChEMBL2147, ChEMBL228, and
ChEMBL244, but produces results comparable to the full model on ChEMBL234 and
ChEMBL239. On the activity-cliff subsets, the full model obtains the lowest
RMSE on every dataset. Both ablated variants are consistently weaker, with
the largest degradation generally occurring when downstream adaptation is
removed. These comparisons show that task-specific adaptation improves
predictions on the evaluated activity-cliff subsets.

Overall, reaction pre-training and downstream adaptation provide
complementary benefits, but their relative contributions vary by task.
Pretraining supplies transferable reaction-effect priors, whereas downstream
adaptation is most beneficial when the target property requires substantial
task-specific recalibration. The exceptions on SIDER and Tox21 further
indicate that adaptation is not uniformly advantageous and should be
interpreted as a dataset-dependent component rather than a guaranteed source
of improvement.

\FloatBarrier
\section{Proxy Estimator Details}

\label{sec:supp_proxy_details}

This section describes the internal reactant-side proxy estimator used by the
complete MolREA framework to provide task-space estimates for generated
reactants during downstream reaction-effect adaptation. It is distinct from
the standalone MLP Proxy ablation, which directly predicts the downstream
target from product descriptors as an independent baseline.

To avoid introducing an additional model-selection stage and to reduce leakage
risk, we use one proxy architecture for every dataset. The architecture is
fixed before all downstream experiments and is a three-layer MLP with two
hidden layers of 128 and 64 units followed by the task-specific output layer.
Each hidden layer uses LayerNorm, SiLU activation, and dropout with probability
0.1. The proxy is trained for at most 500 epochs with AdamW, a batch size of
64, an initial learning rate of \(1\times10^{-3}\), and weight decay of
\(1\times10^{-4}\). A ReduceLROnPlateau scheduler uses a reduction factor of
0.5, patience of 10 epochs, and a minimum learning rate of
\(1\times10^{-5}\); training stops after 30 consecutive epochs without an
internal-validation improvement. The same architecture is used for regression,
binary classification, and multitask classification; regression outputs are
continuous values, whereas classification outputs are converted to
probabilities with a sigmoid function.

The input descriptors are selected based on chemical domain knowledge and
capture physicochemical factors commonly associated with molecular properties,
including lipophilicity, polarity, hydrogen-bonding capacity, molecular size,
flexibility, aromaticity, heteroatom composition, charge-related features, and
functional-group patterns. No candidate proxy algorithms or model families are
compared. In particular, the official validation and test labels are never used
to choose the proxy architecture or its descriptors.

For each downstream run, descriptor normalization statistics are computed from
the products in that run's training split. The training products are then
randomly divided into an internal proxy-training subset and an internal
proxy-validation subset with a 9:1 ratio. The internal validation subset is
used only for learning-rate scheduling and selecting the MLP epoch, while the
official downstream validation and test products remain completely excluded.
After fitting, the proxy is frozen and applied to generated reactants in all
splits to produce \(s_t^{\mathrm{ft}}(r_{ik})\). Thus, all proxy-related
statistics, parameter updates, and checkpoint decisions remain confined to the
official training split.

For regression datasets, the proxy output is a continuous value. For
classification datasets, the proxy output is a class probability in \([0,1]\).
These proxy outputs are used only for auxiliary reaction-effect adaptation; the
final downstream predictor is still trained on the original product labels.

The descriptor sets in
Tables~\ref{tab:supp_proxy_descriptors_standard}--\ref{tab:supp_proxy_descriptors_qm9}
were fixed before any final test evaluation and were selected solely according
to prior chemistry-informed considerations. We did not compute
target-specific descriptor-importance summaries for descriptor selection, nor
did we use validation or test labels to rank, filter, or modify the descriptor
sets. The same fixed descriptor sets were then used throughout proxy-estimator
training and evaluation.

\paragraph{Descriptor abbreviations.}
For compactness, we use the following descriptor abbreviations:
MW = MolWt, HAC = HeavyAtomCount, RotB = NumRotatableBonds,
HBD = NumHDonors, HBA = NumHAcceptors, Het = NumHeteroatoms,
FC = FormalCharge, MaxPC = MaxAbsPartialCharge, Ring = RingCount,
AromR = NumAromaticRings, AliphR = NumAliphaticRings,
HetR = NumHeterocycles, AromHetR = NumAromaticHeterocycles,
SatR = NumSaturatedRings, FracCSP3 = FractionCSP3,
AromProp = AromaticProportion, and HalFrac = HalogenFraction.
Other RDKit descriptor names, including LabuteASA, MolMR, BalabanJ,
BertzCT, PEOE\_VSA, SlogP\_VSA, SMR\_VSA, EState\_VSA,
FpDensityMorgan, BCUT2D descriptors, and functional-group descriptors
with prefix \texttt{fr\_}, are kept in their original RDKit form.

\begin{table*}[p]
\centering
\setlength{\tabcolsep}{3pt}

\begin{tabular}{p{0.15\textwidth}p{0.78\textwidth}}
\hline
Dataset & Descriptor set \\
\hline
ESOL
& {\ttfamily\detokenize{MolLogP, TPSA, NumHDonors, NumHAcceptors, MolWt, HeavyAtomCount, NumRotatableBonds, RingCount, NumAromaticRings, NumAliphaticRings, FractionCSP3, LabuteASA, MolMR, BertzCT, BalabanJ, HallKierAlpha, Kappa1, Kappa2, Kappa3, MaxAbsPartialCharge, FormalCharge, AromaticProportion, SlogP_VSA1, SlogP_VSA2, SlogP_VSA3, SMR_VSA1, SMR_VSA3, EState_VSA1, EState_VSA2, qed}} \\

FreeSolv
& {\ttfamily\detokenize{MolLogP, TPSA, NumHDonors, NumHAcceptors, NumHeteroatoms, FormalCharge, MaxAbsPartialCharge, MolWt, HeavyAtomCount, NumRotatableBonds, FractionCSP3, LabuteASA, MolMR, RingCount, NumAromaticRings, NumAliphaticRings, PEOE_VSA1, PEOE_VSA6, PEOE_VSA10, PEOE_VSA14, SlogP_VSA1, SlogP_VSA4, SlogP_VSA10, SMR_VSA3, SMR_VSA7, EState_VSA1, EState_VSA6}} \\

Lipophilicity
& {\ttfamily\detokenize{MolLogP, TPSA, NumHDonors, NumHAcceptors, NumHeteroatoms, FormalCharge, MaxAbsPartialCharge, MolWt, HeavyAtomCount, NumRotatableBonds, FractionCSP3, LabuteASA, MolMR, RingCount, NumAromaticRings, NumAliphaticRings, AromaticProportion, PEOE_VSA6, PEOE_VSA12, SlogP_VSA1, SlogP_VSA4, SlogP_VSA5, SlogP_VSA10, SlogP_VSA11, SMR_VSA3, SMR_VSA5, SMR_VSA7, EState_VSA1, EState_VSA6}} \\

BACE
& {\ttfamily\detokenize{MolLogP, TPSA, NumHDonors, NumHAcceptors, NumHeteroatoms, FormalCharge, MaxAbsPartialCharge, MolWt, HeavyAtomCount, NumRotatableBonds, FractionCSP3, LabuteASA, MolMR, RingCount, NumAromaticRings, NumAliphaticRings, NumHeterocycles, NumAromaticHeterocycles, NumSaturatedRings, AromaticProportion, PEOE_VSA6, PEOE_VSA12, SlogP_VSA4, SlogP_VSA10, SMR_VSA3, EState_VSA6, fr_amide, fr_NH0}} \\

BBBP
& {\ttfamily\detokenize{MolLogP, TPSA, NumHDonors, NumHAcceptors, NumHeteroatoms, FormalCharge, MaxAbsPartialCharge, MolWt, HeavyAtomCount, NumRotatableBonds, FractionCSP3, LabuteASA, MolMR, RingCount, NumAromaticRings, NumAliphaticRings, NumAromaticHeterocycles, NumSaturatedRings, AromaticProportion, PEOE_VSA6, PEOE_VSA12, SlogP_VSA4, SlogP_VSA10, EState_VSA6, fr_NH0, fr_Ar_N}} \\

Tox21
& {\ttfamily\detokenize{MolLogP, TPSA, NumHDonors, NumHAcceptors, NumHeteroatoms, FormalCharge, MaxAbsPartialCharge, MolWt, HeavyAtomCount, NumRotatableBonds, FractionCSP3, LabuteASA, RingCount, NumAromaticRings, NumAliphaticRings, NumAromaticHeterocycles, NumHeterocycles, NumSaturatedRings, AromaticProportion, HalogenFraction, PEOE_VSA3, PEOE_VSA6, PEOE_VSA10, SlogP_VSA4, SlogP_VSA10, EState_VSA6, FpDensityMorgan2, FpDensityMorgan3, fr_Ar_N, fr_aniline, fr_NH0, qed}} \\

SIDER
& {\ttfamily\detokenize{fr_allylic_oxid, RingCount, AvgIpc, MaxEStateIndex, MaxAbsEStateIndex, NumAliphaticCarbocycles, PEOE_VSA3, fr_sulfide, SlogP_VSA10, NumAromaticHeterocycles, qed, fr_ketone, fr_aniline, NumHeterocycles, FpDensityMorgan3, fr_lactam, NumAliphaticRings, BalabanJ, PEOE_VSA13, NumAromaticRings, fr_Ar_N, NumAromaticCarbocycles, fr_benzene, NumSaturatedCarbocycles, fr_NH0, fr_term_acetylene, BCUT2D_LOGPHI, EState_VSA9, VSA_EState10, fr_bicyclic}} \\
\hline
\end{tabular}
\caption{Descriptor sets used by proxy estimators on standard molecular property benchmarks.}
\label{tab:supp_proxy_descriptors_standard}
\end{table*}

\begin{table*}[p]
\centering
\setlength{\tabcolsep}{3pt}

\begin{tabular}{p{0.18\textwidth}p{0.75\textwidth}}
\hline
Dataset & Descriptor set \\
\hline
ChEMBL228\_Ki
& {\ttfamily\detokenize{MolLogP, TPSA, NumHDonors, NumHAcceptors, NumHeteroatoms, FormalCharge, MaxAbsPartialCharge, MolWt, HeavyAtomCount, NumRotatableBonds, FractionCSP3, LabuteASA, MolMR, RingCount, NumAromaticRings, NumAromaticHeterocycles, AromaticProportion, HalogenFraction, PEOE_VSA6, PEOE_VSA12, SlogP_VSA4, SlogP_VSA10, SMR_VSA7, EState_VSA6, FpDensityMorgan2, fr_Ar_N, fr_aniline, fr_NH0, fr_NH1, qed}} \\

ChEMBL234\_Ki
& {\ttfamily\detokenize{MolLogP, TPSA, NumHDonors, NumHAcceptors, NumHeteroatoms, FormalCharge, MaxAbsPartialCharge, MolWt, HeavyAtomCount, NumRotatableBonds, FractionCSP3, LabuteASA, MolMR, RingCount, NumAromaticRings, NumAromaticHeterocycles, NumSaturatedRings, AromaticProportion, HalogenFraction, PEOE_VSA6, PEOE_VSA12, SlogP_VSA4, SlogP_VSA10, SMR_VSA7, EState_VSA6, FpDensityMorgan2, fr_Ar_N, fr_NH0, fr_NH1, qed}} \\

ChEMBL239\_EC50
& {\ttfamily\detokenize{MolLogP, TPSA, NumHDonors, NumHAcceptors, NumHeteroatoms, FormalCharge, MaxAbsPartialCharge, MolWt, HeavyAtomCount, NumRotatableBonds, FractionCSP3, LabuteASA, MolMR, RingCount, NumAromaticRings, NumAliphaticRings, AromaticProportion, HalogenFraction, PEOE_VSA1, PEOE_VSA6, PEOE_VSA10, SlogP_VSA1, SlogP_VSA4, SlogP_VSA10, SMR_VSA3, EState_VSA1, EState_VSA6, fr_COO, fr_COO2, qed}} \\

ChEMBL244\_Ki
& {\ttfamily\detokenize{MolLogP, TPSA, NumHDonors, NumHAcceptors, NumHeteroatoms, FormalCharge, MaxAbsPartialCharge, MolWt, HeavyAtomCount, NumRotatableBonds, FractionCSP3, LabuteASA, MolMR, RingCount, NumAromaticRings, NumAromaticHeterocycles, AromaticProportion, HalogenFraction, PEOE_VSA6, PEOE_VSA12, SlogP_VSA4, SlogP_VSA10, SMR_VSA3, EState_VSA6, FpDensityMorgan2, fr_amide, fr_amidine, fr_guanido, fr_NH0, qed}} \\

ChEMBL2147\_Ki
& {\ttfamily\detokenize{MolLogP, TPSA, NumHDonors, NumHAcceptors, NumHeteroatoms, FormalCharge, MaxAbsPartialCharge, MolWt, HeavyAtomCount, NumRotatableBonds, FractionCSP3, LabuteASA, MolMR, RingCount, NumAromaticRings, NumAromaticHeterocycles, NumHeterocycles, AromaticProportion, HalogenFraction, PEOE_VSA6, PEOE_VSA12, SlogP_VSA4, SlogP_VSA10, SMR_VSA7, EState_VSA6, FpDensityMorgan2, fr_Ar_N, fr_aniline, fr_NH0, qed}} \\
\hline
\end{tabular}
\caption{Descriptor sets used by proxy estimators on MoleculeACE-derived activity-cliff datasets.}
\label{tab:supp_proxy_descriptors_cliff}
\end{table*}

\begin{table*}[p]
\centering
\setlength{\tabcolsep}{3pt}

\begin{tabular}{p{0.10\textwidth}p{0.83\textwidth}}
\hline
Target & Descriptor set \\
\hline
\(\mu\)
& {\ttfamily\detokenize{HallKierAlpha, TPSA, EState_VSA10, SMR_VSA10, SlogP_VSA2, MolLogP, SMR_VSA3, SMR_VSA2, SlogP_VSA1, SMR_VSA1, NumHeteroatoms, SlogP_VSA8, PEOE_VSA4, PEOE_VSA9, PEOE_VSA10, PEOE_VSA2, AvgIpc, PEOE_VSA8, PEOE_VSA1, SMR_VSA7}} \\

\(\alpha\)
& {\ttfamily\detokenize{LabuteASA, Chi0v, SMR_VSA1, SMR_VSA7, SlogP_VSA6, EState_VSA8, Chi0n, ExactMolWt, HallKierAlpha, MolWt, NumHeteroatoms, BertzCT, EState_VSA9, SlogP_VSA2, Kappa3, SMR_VSA2, MolLogP, Chi3v, Chi3n, PEOE_VSA7}} \\

LUMO
& {\ttfamily\detokenize{HallKierAlpha, EState_VSA10, SMR_VSA7, SlogP_VSA3, PEOE_VSA12, SMR_VSA10, PEOE_VSA1, FractionCSP3, VSA_EState2, Chi1v, Chi1n, BCUT2D_MRHI, SlogP_VSA1, Chi2n, Chi2v, fr_C_O_noCOO, fr_C_O, SMR_VSA5, SMR_VSA1, Chi3v}} \\

Gap
& {\ttfamily\detokenize{HallKierAlpha, SMR_VSA10, SMR_VSA7, SlogP_VSA1, PEOE_VSA11, SlogP_VSA6, MolLogP, BertzCT, AvgIpc, PEOE_VSA10, SMR_VSA1, PEOE_VSA2, SlogP_VSA2, Kappa3, SlogP_VSA10, TPSA, PEOE_VSA12, SlogP_VSA8, EState_VSA8, PEOE_VSA1}} \\

\(R^2\)
& {\ttfamily\detokenize{Kappa3, Chi0, LabuteASA, Kappa2, NumRotatableBonds, ROTATABLE_BOND_COUNT, Kappa1, MolMR, NumValenceElectrons, Chi0n, RingCount, Chi0v, MolWt, ExactMolWt, AvgIpc, Ipc, Phi, NumAliphaticRings, HeavyAtomCount, SPS}} \\

ZPVE
& {\ttfamily\detokenize{Chi0v, HallKierAlpha, LabuteASA, BertzCT, Chi0n, MolWt, Kappa1, ExactMolWt, Chi1n, PEOE_VSA1, NumHeteroatoms, SMR_VSA1, MolLogP, SlogP_VSA1, Chi1v, SlogP_VSA2, PEOE_VSA5, TPSA, SMR_VSA7, SlogP_VSA8}} \\

\(U_0\)
& {\ttfamily\detokenize{MolWt, ExactMolWt, NumHeteroatoms, SMR_VSA1, LabuteASA, SlogP_VSA1, Chi0v, TPSA, MolLogP, Chi0n, Chi1n, Chi1, Chi1v, BertzCT, EState_VSA10, HallKierAlpha, SlogP_VSA10, SlogP_VSA3, SlogP_VSA2, EState_VSA9}} \\

\(U_{298}\)
& {\ttfamily\detokenize{ExactMolWt, MolWt, NumHeteroatoms, SMR_VSA1, LabuteASA, HeavyAtomMolWt, NOCount, NumHAcceptors, SlogP_VSA1, TPSA, MinEStateIndex, Chi0v, Chi0, BCUT2D_MWHI, HeavyAtomCount, NumValenceElectrons, MinAbsPartialCharge, MaxPartialCharge, PEOE_VSA1, MaxAbsEStateIndex}} \\

\(H_{298}\)
& {\ttfamily\detokenize{MolWt, ExactMolWt, NumHeteroatoms, SMR_VSA1, LabuteASA, HeavyAtomMolWt, NOCount, NumHAcceptors, SlogP_VSA1, TPSA, MinEStateIndex, Chi0v, Chi0, BCUT2D_MWHI, HeavyAtomCount, NumValenceElectrons, MinAbsPartialCharge, MaxPartialCharge, PEOE_VSA1, MaxAbsEStateIndex}} \\

\(G_{298}\)
& {\ttfamily\detokenize{ExactMolWt, MolWt, NumHeteroatoms, SMR_VSA1, LabuteASA, HeavyAtomMolWt, NOCount, NumHAcceptors, SlogP_VSA1, TPSA, MinEStateIndex, Chi0v, Chi0, BCUT2D_MWHI, HeavyAtomCount, NumValenceElectrons, MinAbsPartialCharge, MaxPartialCharge, PEOE_VSA1, MaxAbsEStateIndex}} \\
\hline
\end{tabular}
\caption{Target-specific descriptor sets used by proxy estimators on QM9.}
\label{tab:supp_proxy_descriptors_qm9}
\end{table*}

\clearpage
\section{Controlled Experiments and Protocol Diagnostics}
\subsection{Context and Target Controls on the Standard Benchmarks}
\label{sec:supp_standard_controls}

Tables~\ref{tab:supp_controlled_means} and~\ref{tab:supp_controlled_paired}
report the full results for the controlled comparisons. These runs use
the same downstream splits within each comparison. They share the
pretrained initialization and downstream budget of 50 adaptation and
100 fusion epochs. In this controlled suite, adaptation statistics
are fitted to observed training product labels, and the slot loss
averages within each product before aggregating products. The proxy
predictions come from the same training-fitted estimator within each
split.

The original-context, product-copy, shuffled, and BRICS variants use
zero RXNFP. The product-copy control repeats each product graph,
fingerprint, and proxy estimate in all three reactant slots. The shuffled
control reassigns whole precursor sets within each partition, stratified
by capped reactant count. Singleton and empty groups keep their original
assignments. The BRICS control cuts the applicable bonds, caps the
resulting fragments with hydrogen, and retains up to three unique
fragments ordered by heavy atom count. The same product encoder,
auxiliary architecture, and fusion head are used in all four variants.

For the adaptation target comparison, both variants use the original
precursor context and cached RXNFP. The subtraction variant supervises
each slot by the normalized product label. At fusion, it subtracts
the normalized precursor proxy from that slot's predicted product
value. Both variants retain the separate absolute auxiliary head and
use the same loss weighting and final fusion architecture.

\begin{table*}[!t]
\centering
\small
\setlength{\tabcolsep}{3pt}
\begin{tabular}{@{}llrrrrrr@{}}
\hline
Dataset & Metric & Precursors & Product copies & Shuffled & BRICS & Direct delta & Subtraction \\
\hline
ESOL & RMSE & \(0.8107\ (0.1497)\) & \(0.7657\ (0.1225)\) & \(0.8242\ (0.1782)\) & \(0.7932\ (0.1443)\) & \(0.8062\ (0.1503)\) & \(0.8339\ (0.1809)\) \\
FreeSolv & RMSE & \(1.8472\ (0.1847)\) & \(1.8131\ (0.2411)\) & \(1.9338\ (0.2105)\) & \(1.8184\ (0.2059)\) & \(1.8657\ (0.2060)\) & \(1.8792\ (0.2251)\) \\
Lipo & RMSE & \(0.6806\ (0.0258)\) & \(0.7370\ (0.0456)\) & \(0.6911\ (0.0258)\) & \(0.6745\ (0.0200)\) & \(0.6824\ (0.0230)\) & \(0.6870\ (0.0281)\) \\
BACE & AUC & \(0.8745\ (0.0518)\) & \(0.8260\ (0.0597)\) & \(0.8680\ (0.0344)\) & \(0.8665\ (0.0387)\) & \(0.8763\ (0.0548)\) & \(0.8740\ (0.0519)\) \\
BBBP & AUC & \(0.9109\ (0.0245)\) & \(0.8997\ (0.0400)\) & \(0.9081\ (0.0273)\) & \(0.9188\ (0.0199)\) & \(0.9093\ (0.0242)\) & \(0.9123\ (0.0182)\) \\
SIDER & AUC & \(0.6247\ (0.0401)\) & \(0.6159\ (0.0395)\) & \(0.5915\ (0.0589)\) & \(0.6421\ (0.0416)\) & \(0.6320\ (0.0399)\) & \(0.6275\ (0.0376)\) \\
Tox21 & AUC & \(0.8041\ (0.0208)\) & \(0.7984\ (0.0180)\) & \(0.8101\ (0.0161)\) & \(0.8186\ (0.0128)\) & \(0.8031\ (0.0200)\) & \(0.8062\ (0.0189)\) \\
\hline
\end{tabular}
\caption{Controlled downstream scores. Each cell reports the mean (sample standard deviation) over five splits. Lower RMSE and higher ROC-AUC (0--1) indicate better performance. The four context variants zero RXNFP. The two target variants share the original RXNFP.}
\label{tab:supp_controlled_means}
\end{table*}

\begin{table*}[!t]
\centering
\small
\setlength{\tabcolsep}{3pt}
\begin{tabular}{@{}lrrrr@{}}
\hline
Dataset & Precursors vs. copies & Paired vs. shuffled & BRICS vs. precursors & Direct delta vs. subtraction \\
\hline
ESOL & \(-0.0450\ (0.0460)\), 1/5 & \(+0.0135\ (0.0500)\), 3/5 & \(+0.0176\ (0.0766)\), 3/5 & \(+0.0276\ (0.0339)\), 4/5 \\
FreeSolv & \(-0.0342\ (0.1953)\), 3/5 & \(+0.0866\ (0.1285)\), 4/5 & \(+0.0288\ (0.1299)\), 2/5 & \(+0.0135\ (0.0714)\), 4/5 \\
Lipo & \(+0.0564\ (0.0285)\), 5/5 & \(+0.0105\ (0.0217)\), 2/5 & \(+0.0061\ (0.0158)\), 4/5 & \(+0.0046\ (0.0144)\), 3/5 \\
BACE & \(+0.0485\ (0.0304)\), 4/5 & \(+0.0065\ (0.0207)\), 2/5 & \(-0.0080\ (0.0230)\), 2/5 & \(+0.0024\ (0.0037)\), 4/5 \\
BBBP & \(+0.0111\ (0.0251)\), 3/5 & \(+0.0028\ (0.0117)\), 3/5 & \(+0.0079\ (0.0212)\), 3/5 & \(-0.0030\ (0.0064)\), 1/5 \\
SIDER & \(+0.0089\ (0.0250)\), 3/5 & \(+0.0333\ (0.0460)\), 4/5 & \(+0.0174\ (0.0302)\), 2/5 & \(+0.0045\ (0.0071)\), 4/5 \\
Tox21 & \(+0.0057\ (0.0079)\), 4/5 & \(-0.0060\ (0.0151)\), 2/5 & \(+0.0145\ (0.0152)\), 3/5 & \(-0.0031\ (0.0029)\), 1/5 \\
\hline
\end{tabular}
\caption{Paired score differences in raw RMSE units or ROC-AUC (0--1), oriented so higher values favor the first variant. Each entry reports the mean (sample standard deviation) and the fraction of splits favoring that variant.}
\label{tab:supp_controlled_paired}
\end{table*}

\subsection{Parameter-Matched Precursor Control on MoleculeACE}
\label{sec:supp_moleculeace_precursor_control}

Table~\ref{tab:clif_precursor_control} reports cliff-only RMSE for the
paired precursor control. We use the fixed official CLIF test set for each
of the five datasets and the same five training/validation folds for both
variants. Each pair shares one training-fitted proxy, the same
descriptor-delta checkpoint, and initialization seed 0. The two variants
are adapted separately with zero RXNFP. The product-copy variant replaces
each valid precursor slot with the product graph, Morgan fingerprint, and
proxy estimate for the product. The slot mask remains the same in both variants.

The adaptation stage runs for 50 epochs with batch size 128. It uses
statistics fitted on observed training product labels and averages the
slot errors within each product before averaging over products. The
adaptation checkpoint is selected by validation product reconstruction RMSE.
The reaction branch is then frozen. The fusion stage runs for 100 epochs
and selects the checkpoint by RMSE on the full validation set.

Table~\ref{tab:supp_clif_precursor_full_test} reports the corresponding
full-test scores. The original precursors yield lower mean RMSE on all
five datasets and lower RMSE in 24 of the 25 paired folds. On ChEMBL234\_Ki, the full-test RMSE favors precursors. The
mean cliff-only RMSE on that dataset favors the product copies.

\begin{table*}[!t]
\centering
\small
\setlength{\tabcolsep}{6pt}
\begin{tabular}{@{}lrrrrr@{}}
\hline
Dataset & Test size & Precursors & Product copies & \(\Delta\) & Precursor wins \\
\hline
ChEMBL2147\_Ki & 294 & \(0.7185\ (0.0062)\) & \(0.7768\ (0.0552)\) & \(+0.0583\ (0.0561)\) & 4/5 \\
ChEMBL228\_Ki & 342 & \(0.7335\ (0.0311)\) & \(0.8008\ (0.0334)\) & \(+0.0673\ (0.0184)\) & 5/5 \\
ChEMBL234\_Ki & 733 & \(0.7389\ (0.0080)\) & \(0.7646\ (0.0105)\) & \(+0.0257\ (0.0122)\) & 5/5 \\
ChEMBL239\_EC50 & 347 & \(0.7652\ (0.0152)\) & \(0.8332\ (0.0278)\) & \(+0.0681\ (0.0247)\) & 5/5 \\
ChEMBL244\_Ki & 621 & \(0.7896\ (0.0103)\) & \(0.8335\ (0.0159)\) & \(+0.0440\ (0.0202)\) & 5/5 \\
\hline
\end{tabular}
\caption{Full-test RMSE for the parameter-matched precursor control in
Table~\ref{tab:clif_precursor_control}. Entries show mean (sample standard
deviation) across five paired training/validation folds. The official test
set is fixed within each dataset. Scores are in raw RMSE units.
\(\Delta\) is the paired difference between product-copy and precursor
RMSE. The last column counts folds with lower precursor RMSE.}
\label{tab:supp_clif_precursor_full_test}
\end{table*}

\subsection{Pretraining Initialization and Descriptor Objectives}

The initialization comparison in Table~\ref{tab:supp_pretraining_controls}
uses the same downstream data, controls, and optimizer settings for
the existing pretrained initialization and random initialization. We also trained
two matched descriptor objective variants on a separate set of 149,411
USPTO reactions. This experiment groups reactions by canonical product
for a 134,470/14,941 train/validation partition. Both variants receive
the same molecular graphs, fingerprints, RXNFP, and standardized
reactant descriptors. Their standardization uses training product
descriptors. They share the architecture, one initialization, and a
100-epoch budget. A common product-reconstruction validation error
selects the checkpoint. Both sets of weights then initialize direct
delta adaptation on the same ESOL and Tox21 splits, followed by
training the fusion module.

Using exact canonical SMILES matches from the available records, we
verified 4--9 ESOL and 35--54 Tox21 test products per split in the training
partition of this USPTO corpus. Both models see the same structures and
derive their pretraining targets from RDKit descriptors.

\begin{table}[t]
\centering
\small
\setlength{\tabcolsep}{3pt}
\begin{tabular}{@{}lrr@{}}
\hline
Initialization / objective & ESOL RMSE & Tox21 AUC \\
\hline
Random initialization & \(1.0025\ (0.1460)\) & \(0.7921\ (0.0198)\) \\
Existing pretrained weights & \(0.8062\ (0.1503)\) & \(0.8031\ (0.0200)\) \\
Matched delta pretraining & \(0.8058\ (0.2066)\) & \(0.8000\ (0.0214)\) \\
Matched absolute pretraining & \(0.8032\ (0.1436)\) & \(0.8058\ (0.0148)\) \\
\hline
\end{tabular}
\caption{Mean (sample standard deviation) over five downstream splits. Both pretrained objectives in the matched run use the same downstream delta objective. The first two rows compare random initialization with an existing checkpoint.}
\label{tab:supp_pretraining_controls}
\end{table}

\subsection{Cross-Fitting and Prediction-Only Stacking}
\label{sec:supp_cross_fitting}

For each outer split of ESOL and Tox21, we partition the training
molecules into scaffold-disjoint halves \(A\) and \(B\). Each auxiliary
checkpoint uses one half for fitting its proxy, normalization statistics,
and auxiliary model. The in-sample protocol fits the fusion head on the
same half. The cross-fitted protocol fits it on the opposite half, with
fusion statistics also fitted on that half. Each protocol averages two
test predictions, using values in the original units for ESOL and class
probabilities for Tox21. The outer validation set selects checkpoints
and the test set remains held out until evaluation.

For the stacking comparison, we reuse the same cross-fitted checkpoints
from the product-only auxiliary branch, which uses three product copies,
zero RXNFP, and an absolute product objective. The product embedding
enters each variant. We use the same fusion architecture and mask
auxiliary coordinates to expose no auxiliary features, only absolute
scalar predictions, or the full feature group. The full feature group
includes representations, auxiliary predictions, and fused hidden
states. Table~\ref{tab:supp_cross_fit_stacking} reports the two diagnostics.

\begin{table}[t]
\centering
\small
\setlength{\tabcolsep}{2pt}
\begin{tabular}{@{}lrr@{}}
\hline
Fusion inputs and protocol & ESOL RMSE & Tox21 AUC \\
\hline
Full MolREA, in-sample & \(0.8281\ (0.1758)\) & \(0.8004\ (0.0235)\) \\
Full MolREA, cross-fitted & \(0.8818\ (0.2172)\) & \(0.8137\ (0.0129)\) \\
Product embedding & \(1.1914\ (0.2751)\) & \(0.7807\ (0.0206)\) \\
+ Scalar auxiliary predictions & \(1.0331\ (0.2899)\) & \(0.7900\ (0.0217)\) \\
+ Full auxiliary features & \(0.7623\ (0.1051)\) & \(0.8153\ (0.0146)\) \\
Split wins (full vs.\ scalar) & \(5/5\) & \(5/5\) \\
\hline
\end{tabular}
\caption{Mean (sample standard deviation) over five outer splits.
The first two rows compare fusion protocols for MolREA. The next three
use the same product-only auxiliary checkpoints and cross-fitted protocol.
The final row counts splits favoring full features over scalar predictions.}
\label{tab:supp_cross_fit_stacking}
\end{table}

\subsection{Additional Context and Cost Diagnostics}

\begin{table*}[!t]
\centering
\small
\setlength{\tabcolsep}{3pt}
\begin{tabular}{@{}lrrr@{}}
\hline
Dataset & Test count & Top-2 vs. Top-1 & Top-3 vs. Top-1 \\
\hline
ESOL & 105--109 & \(-0.0074\ (0.0508)\), 2/5 & \(-0.0538\ (0.0480)\), 1/5 \\
FreeSolv & 59--62 & \(+0.0511\ (0.0898)\), 3/5 & \(+0.0999\ (0.0832)\), 5/5 \\
Lipo & 399--405 & \(-0.0145\ (0.0155)\), 1/5 & \(-0.0284\ (0.0193)\), 0/5 \\
BACE & 128--144 & \(-0.0084\ (0.0144)\), 2/5 & \(-0.0133\ (0.0175)\), 1/5 \\
BBBP & 159--176 & \(+0.0025\ (0.0183)\), 3/5 & \(-0.0063\ (0.0209)\), 2/5 \\
SIDER & 118--122 & \(+0.0011\ (0.0233)\), 2/5 & \(-0.0030\ (0.0254)\), 2/5 \\
Tox21 & 697--713 & \(+0.0055\ (0.0052)\), 4/5 & \(+0.0020\ (0.0079)\), 2/5 \\
\hline
\end{tabular}
\caption{Candidate replacements on the shared test subset. Each score difference is oriented so higher values favor the alternative, in raw RMSE or ROC-AUC units. Cells give the mean (sample standard deviation) and split count favoring the alternative.}
\label{tab:supp_context_rank}
\end{table*}

\begin{table*}[!t]
\centering
\begin{minipage}[t]{0.47\textwidth}
\centering
\small
\setlength{\tabcolsep}{3pt}
\begin{tabular}{@{}lrrrr@{}}
\hline
Dataset & Products & Ref. & Compared & Exact \\
\hline
ESOL & 1115 & 93 & 93 & 13 \\
FreeSolv & 635 & 72 & 72 & 11 \\
Lipo & 4100 & 160 & 160 & 36 \\
BACE & 1454 & 13 & 13 & 12 \\
BBBP & 1760 & 78 & 77 & 5 \\
SIDER & 1225 & 110 & 108 & 11 \\
Tox21 & 7381 & 570 & 568 & 58 \\
ChEMBL2147\_Ki & 1456 & 5 & 5 & 1 \\
ChEMBL228\_Ki & 1704 & 14 & 14 & 2 \\
ChEMBL234\_Ki & 3657 & 21 & 21 & 3 \\
ChEMBL239\_EC50 & 1721 & 6 & 6 & 1 \\
ChEMBL244\_Ki & 3097 & 24 & 24 & 5 \\
\hline
\end{tabular}
\caption{Agreement with recorded USPTO precursor sets. Ref.\ counts
products with at least one record. Compared requires a cached Top-1 set
and a record. Exact counts cases that match a recorded set.}
\label{tab:supp_recorded_context}
\end{minipage}\hfill
\begin{minipage}[t]{0.47\textwidth}
\centering
\small
\setlength{\tabcolsep}{3pt}
\begin{tabular}{@{}lrr@{}}
\hline
Dataset & Nearest similarity & Out of range (\%) \\
\hline
ESOL & 0.523 & 4.0 \\
FreeSolv & 0.501 & 7.1 \\
Lipo & 0.533 & 7.2 \\
BACE & 0.610 & 21.4 \\
BBBP & 0.538 & 4.1 \\
SIDER & 0.502 & 1.9 \\
Tox21 & 0.600 & 0.5 \\
ChEMBL2147\_Ki & 0.575 & 26.7 \\
ChEMBL228\_Ki & 0.549 & 13.1 \\
ChEMBL234\_Ki & 0.514 & 18.4 \\
ChEMBL239\_EC50 & 0.764 & 11.1 \\
ChEMBL244\_Ki & 0.653 & 35.5 \\
\hline
\end{tabular}
\caption{Applicability domain of proxy inputs. Nearest similarity is the
mean split-level median of the maximum Tanimoto similarity. Out of range
is the mean split-level percentage of precursors with at least one
descriptor outside the corresponding training-product range.}
\label{tab:supp_proxy_domain}
\end{minipage}
\end{table*}

\paragraph{Candidate sensitivity.}
We order valid, distinct cached precursor sets by their stored expansion
rank. At inference, we replace the Top-1 set with the second or third set
in this order. The model is trained with Top-1 and frozen for the
comparison, and all three candidates use zero RXNFP. The evaluation uses
the same test products with all three candidates available.
Table~\ref{tab:supp_context_rank} gives the direction and size of the
prediction changes on that subset.

\paragraph{Agreement with recorded precursors.}
We matched the processed products to a reference archive of 149,411
USPTO reactions by canonical isomeric SMILES. For records with multiple
product fragments, we used the fragment with the most heavy atoms. We
removed atom maps, retained stereochemistry, and compared each complete
cached Top-1 precursor set before slot truncation with the recorded sets
for the same product. Table~\ref{tab:supp_recorded_context} reports exact
matches to at least one recorded set. The reference archive shares the
USPTO data source used for pretraining. These counts measure agreement
with the available records, which cover a subset of products and routes.

\paragraph{Proxy accuracy on labeled precursors.}
For a subset of generated precursors with observed labels for the same
endpoints, we evaluate the proxy on structures matched to held-out test
molecules. ESOL has 7--9 labeled precursors per split. The proxy gives
mean RMSE 0.4805 versus 1.5732 for the training-mean predictor. Tox21 has
42--57 labeled precursors per split, with mean Brier score 0.0464 versus
0.0604 for the training-prevalence predictor. On the labeled
ChEMBL228\_Ki subset, the proxy RMSE is 1.1299 versus 1.1146 for the
training mean. These estimates describe the precursor subsets with
available labels.

\paragraph{Proxy applicability domain.}
For each split, we compared the unique valid precursor SMILES in the
cached contexts with the products used to train the proxy. For each
precursor, we computed the maximum ECFP Tanimoto similarity to a training
product and checked whether any proxy input descriptor fell outside its
training range. Table~\ref{tab:supp_proxy_domain} reports the means across
five splits of the median nearest similarity and the percentage of
precursors with an out-of-range descriptor. These measures characterize
coverage of the precursor structures and descriptors. The labeled subset
above provides the direct proxy error measurements.

\paragraph{Cached-input inference.}
We measure synchronous wall-clock inference from cached molecular and
reaction features on ESOL and Tox21 at batch sizes 1 and 32. MolREA's
median latency ranges from 12.19 to 14.93 ms per batch. The GIN+FP
controls range from 1.96 to 2.23 ms per batch. The measurement starts
after graph construction, context generation, RXNFP computation,
and proxy inference.